\pdfoutput=1
\documentclass[11pt]{article}
\usepackage[margin=1in]{geometry}
\usepackage[T1]{fontenc}
\usepackage{lmodern}
\usepackage{microtype}
\usepackage{amsmath,amssymb,mathtools}
\usepackage{booktabs}
\usepackage{graphicx}
\usepackage{algorithm}
\usepackage{algpseudocode}
\usepackage{tikz}
\usetikzlibrary{positioning}
\usepackage[round]{natbib}
\usepackage[hidelinks]{hyperref}
\usepackage[nameinlink,capitalise]{cleveref}

\newcommand{\R}{\mathbb{R}}
\newcommand{\E}{\mathbb{E}}
\newcommand{\argmax}{\operatorname*{arg\,max}}
\newcommand{\argmin}{\operatorname*{arg\,min}}
\newcommand{\snap}{\operatorname{snap}}
\newcommand{\KL}{\operatorname{KL}}

\title{Discrete Optimization, Continuous Proxies and Machine Learning Best Practice for RLHF and Fast Indexes}
\author{David Rohde}
\date{Working paper}

\begin{document}
\maketitle

\begin{abstract}
Improving many deployed machine learning systems can be viewed as discrete combinatorial optimization. Large language models take a discrete combinatorial input (a sequence of tokens) and must quickly map it to a discrete combinatorial output (another sequence of tokens). Similarly, personalization and recommender systems take a sequence of discrete events and quickly map it to a discrete combinatorial output (a list of recommendations or personalization settings). Yet deep learning tooling---the key technology behind modern language models and personalization systems---is built around automatic differentiation, which is fundamentally suited to \emph{continuous} optimization.
This raises two central questions: \emph{How can continuous optimization (using derivatives) be used to solve discrete combinatorial optimization problems?} \emph{And is the success of current systems based in part on optimizing continuous proxies rather than the true combinatorial objective?}

This paper introduces the ``surrogate and snap'' algorithm (S\&S), connects it to the straight-through estimator (STE) and Gumbel-Softmax, and contrasts this family with discrete search algorithms such as tabu search, simulated annealing, and genetic algorithms. We argue that policy-relaxation algorithms (including REINFORCE-based methods such as GRPO) belong in the search category with respect to the action space: they differentiate the policy rather than the reward, and interact with the reward only through sampled values. The two families play fundamentally different roles. Surrogate-based methods use the continuous structure of an extension of the reward to locate good discrete actions---either as a final solution or as a starting point for local search. Search and policy-relaxation methods optimize the true discrete objective directly, but must explore an enormous action space from values alone. We argue that when a meaningful differentiable surrogate exists, surrogate-based optimization uses problem structure and derivatives more effectively than value-only search, and support this with controlled examples and analysis. We then apply surrogate-based optimization to LLMs (via RLHF) and outline the parallel formulation for recommender indexing. In controlled parallel-generator RLHF pilots comparing S\&S against policy-gradient methods (GRPO and REINFORCE), neither family consistently wins or produces strong generation on its own: both collapse to low-loss repetitive outputs on multi-prompt fixed-length runs, and on a single-prompt early-stopping test S\&S attains higher discrete reward than baseline-free REINFORCE yet suffers a severe surrogate-to-snap gap, whereas the post-trained autoregressive model already supplies strong proposals. Finally, we argue that current successful recipes work around the difficulty of discrete optimization partly by hiding the discrete decision step (e.g., via autoregressive sampling or beam search) and partly by targeting continuous or predictive proxies (ones that do not cleanly reduce to the underlying discrete optimization problem).
\end{abstract}

\section{Introduction}\label{sec:intro}

Modern deep learning owes much of its engineering leverage to automatic differentiation: given a smooth objective over continuous parameters, a single backward pass provides directional information across millions of coordinates simultaneously \citep{robbins1951,kingma2015adam,loshchilov2019adamw}. Yet many of the highest-impact systems built with deep learning do not output continuous numbers at deployment. A large language model (LLM) takes a discrete sequence of prompt tokens and must rapidly emit a discrete sequence of response tokens. A recommender or retrieval system takes a discrete sequence of user events or a query and must rapidly return an item, a semantic identifier, or an ordered slate of items from a large catalogue. In each case, evaluating every candidate combinatorial output at inference time is infeasible, so deployment requires a fast, low-memory \emph{discrete decision rule} $g: x \mapsto a$ chosen from a restricted implementable class $\mathcal{G}$ to maximize expected utility $V(g) = \E_x[R(g(x), x)]$.

Choosing $g \in \mathcal{G}$ is a discrete combinatorial optimization problem. Because $a$ belongs to a finite (though combinatorially vast) set $\mathcal{A}$, the reward $R(a,x)$ has no derivative with respect to $a$, and the objective $V(g)$ is piecewise constant in any continuous parameters that index $g$. Practice nonetheless applies gradient-based optimization to these systems routinely---via maximum-likelihood predictive proxies, knowledge distillation \citep{hinton2015distilling,kim2016seqkd}, straight-through estimators \citep{bengio2013ste}, Gumbel-Softmax relaxations \citep{jang2017gumbel,maddison2017concrete}, and stochastic policy-gradient methods such as REINFORCE \citep{williams1992}, PPO, and GRPO. This tension motivates two central questions:
\begin{enumerate}
    \item \emph{What role can derivatives actually play in optimizing fast discrete decision rules?}
    \item \emph{To what extent does the empirical success of incumbent ML recipes rely on optimizing continuous or predictive proxies rather than the true combinatorial objective $V(g)$?}
\end{enumerate}

We organize our answer around a sharp distinction between two routes for bringing optimization to discrete decision rules:
\begin{itemize}
    \item \textbf{Route 1 (Value-only discrete search and policy relaxation).} Search the discrete action or rule space directly using only evaluations of $R(a,x)$---as in local search, tabu search \citep{glover1986}, simulated annealing \citep{kirkpatrick1983}, genetic algorithms \citep{holland1975}, and the cross-entropy method \citep{rubinstein2004}. Crucially, we show that \emph{policy relaxations} (replacing $g(x)$ by a stochastic distribution $\pi_\theta(\cdot\mid x)$ and optimizing $\E_{a\sim\pi_\theta}[R(a,x)]$ via REINFORCE, RLOO, PPO, or GRPO) belong in this same value-only search family with respect to the action space. Their gradient differentiates $\log\pi_\theta$, never $R$: over the $|\mathcal{A}|$-simplex the expected reward is linear in $\pi$, so even a zero-variance exact policy gradient sees $R$ only as an unstructured table of scalar values. This limitation is structural and separate from the standard criticism that score-function estimators suffer from high Monte Carlo variance.
    \item \textbf{Route 2 (Embedding surrogates and Surrogate \& Snap).} When actions carry continuous coordinates $\phi(a) \in \R^d$ and the reward admits a smooth continuous extension $\tilde{R}(x, \zeta)$ agreeing with $R$ on action embeddings, $\tilde{R}(x, \phi(a)) = R(a, x)$, one gradient $\nabla_\zeta \tilde{R}$ conveys directional information across an entire neighbourhood of actions simultaneously. We formalize this via the \emph{Surrogate and Snap} (S\&S) algorithm: optimize $\tilde{R}$ continuously (either per context or through a parametric rule $\zeta_\theta(x)$), \emph{snap} the continuous solution back to a discrete action embedding $h(\zeta) = \argmin_a \|\zeta - \phi(a)\|$, and optionally refine with local discrete search evaluated under the exact reward $R$.
\end{itemize}

\paragraph{Contributions and roadmap.}
This paper develops the unified framework in two parts---first establishing the case for surrogate-based optimization on controlled problems (\cref{sec:mappings,sec:surrogate}), and then confronting why incumbent large-scale pipelines depart from that framing (\cref{sec:applying,sec:rlhf,sec:reco}):
\begin{enumerate}
    \item \textbf{Unified discrete decision-rule framing (\cref{sec:mappings}).} We formulate deployed ML systems across retrieval, semantic IDs, distillation, and language generation under a single-step expected reward $V(g) = \E_x[R(g(x), x)]$, separating the reward $R$ from the deployable rule class $\mathcal{G}$ (trees of cheap tests). Supplementary taxonomies (direct optimization versus predictive proxies, fast similarity indexes such as LSH/HNSW, and a three-class reward taxonomy) are collected in \cref{app:direct_and_indexes,sec:three_classes}.
    \item \textbf{The case for Surrogate \& Snap on controlled toys (\cref{sec:surrogate}).} We introduce S\&S and demonstrate its advantages over both competing surrogate heuristics and value-only search. On 2D vector-field toys, S\&S converges smoothly to continuous optima where STE chatters across Voronoi boundaries and Gumbel-Softmax suffers a temperature--saturation trade-off. Across quadratic, softplus-quadratic, and rotated multivariate quartic benchmarks up to $(l,d,V) = (3,4,16)$ and $V=64$, S\&S uses $O(1)$ gradient passes independent of $V$, \emph{improves} as embedding density $V$ grows (the exact regime where value-only search degrades), reaches $80\%$--$100\%$ near-optimal solutions across most families when paired with lightweight one-block local search, and on a learned neural decision rule outperforms factorized GRPO across all three reward families at one-third the forward-evaluation budget. We also prove structurally why policy relaxation (REINFORCE/GRPO) belongs in the value-only search family even at zero gradient variance.
    \item \textbf{Bridging to deployed ML recipes (\cref{sec:applying,sec:rlhf,sec:reco}).} \Cref{sec:applying} frames the central practical puzzle: if S\&S is the principled way to bring automatic differentiation to discrete optimization, why do incumbent RLHF and recommender-indexing pipelines rely on policy relaxation, autoregressive decoding, or sequence-modelling proxies instead? \Cref{sec:rlhf} develops a fixed policy-independent RLHF objective $R_\beta(a,x) = r(x,a)/\sigma_r + \beta\log\pi_{\mathrm{LM}}(a\mid x)$ and its continuous convex-hull surrogate $\tilde{R}_\beta$, checks convex-hull snapping at inference time on SmolLM2-135M, and reports parallel-generator RLHF pilots (Qwen3/Skywork) comparing S\&S against GRPO, REINFORCE, and direct autoregressive decoding---revealing repetition collapse, a large surrogate-to-snap gap on single-prompt optimization, and the dominant role of strong autoregressive proposals. \Cref{sec:reco} outlines the parallel stub for personalization and recommendation (deferred to a future revision), and \cref{sec:conclusion} summarizes our findings.
\end{enumerate}

\section{Most Deployed Machine Learning Systems Are Fast Discrete (Combinatorial) Mappings}\label{sec:mappings}

\subsection{Contexts, Discrete Decisions, and Expected Value}\label{sec:problem_setup}

A wide range of deployed machine learning systems share the following single-step structure. A discrete combinatorial \emph{context} $x \in \mathcal{X}$ arrives from a distribution $P(x)$ (for example, a user's event history or a text prompt), and the system must select a discrete combinatorial \emph{action} $a \in \mathcal{A}$ (an item from a catalogue, an ordered slate of recommendations, a tuple of semantic IDs, or a sequence of $\ell$ output tokens $a = (a_1,\dots,a_\ell)$). The quality of choosing $a$ in context $x$ is measured by a scalar \emph{reward} (or utility) $R(a, x)$. A deterministic \emph{decision rule} $g: \mathcal{X} \to \mathcal{A}$ maps each context to an action, and its performance is its expected reward:
\begin{equation}\label{eq:expected_value}
    V(g) = \E_{x \sim P}\bigl[R(g(x), x)\bigr] = \sum_{x} P(x)\, R\bigl(g(x), x\bigr),
\end{equation}
with an integral when $x$ is continuous. Throughout this paper we reserve $g$ for deterministic decision rules and reserve $\pi_\theta(\cdot \mid x)$ strictly for probabilistic policies introduced as relaxations in \cref{sec:surrogate}.

The unconstrained optimum $g^\star(x) = \argmax_{a \in \mathcal{A}} R(a, x)$ cannot be deployed directly for two reasons:
\begin{itemize}
    \item \textbf{Inference cost.} Computing $R(a, x)$ over all $a \in \mathcal{A}$ is impossible when $|\mathcal{A}|$ is large (millions of catalogue items, $\binom{N}{\ell}\ell!$ slates, or $V^\ell$ token sequences).
    \item \textbf{Memory and generalization.} Storing $g^\star$ as a lookup table is impossible when $\mathcal{X}$ is combinatorially large or continuous, so $g(x)$ must be computed on the fly from compact parameters that generalize across unseen contexts.
\end{itemize}
We therefore optimize over a restricted \emph{deployable rule class} $\mathcal{G}$ of fast, low-memory mappings:
\begin{equation}\label{eq:main_opt}
    g^* \in \argmax_{g \in \mathcal{G}} V(g).
\end{equation}
Note that although many applications unfold over multiple turns, focusing on the single-step value \eqref{eq:expected_value} loses little conceptually: in multi-turn sequential settings, $R(a, x)$ plays the role of a long-run state--action value (a $Q$-function), reducing each deployment decision to maximizing \eqref{eq:expected_value} over $\mathcal{G}$.

\begin{table}[tbp]
\centering\footnotesize
\setlength{\tabcolsep}{5pt}
\begin{tabular}{@{}p{2.9cm}p{3.0cm}p{4.3cm}p{4.5cm}@{}}
\toprule
Domain & Context $x$ & Discrete action $a$ & Reward $R(a, x)$ \\
\midrule
Decision theory & state, stimulus & choice & utility \\
Retrieval / fast index & query, user history & catalogue item or slate & relevance / expected clicks \\
Semantic IDs & user state & tuple of discrete codes $a_{1:\ell}$ & item relevance under code lookup \\
Distillation & input prompt / state & label or token block $a_{1:\ell}$ & teacher score (e.g., $\log\pi_{\mathrm{teach}}$) \\
RLHF / LLM decoding & prompt token sequence & response token sequence $a_{1:\ell}$ & preference reward + LM prior \\
\bottomrule
\end{tabular}
\caption{The single-step objective $V(g) = \E_x[R(g(x), x)]$ across five deployed machine learning settings.}
\label{tab:vocab}
\end{table}

\paragraph{Keeping the reward $R$ separate from the rule class $\mathcal{G}$.}
A central design principle is that $R$ and $\mathcal{G}$ originate from different places. The reward $R$ encodes what is desirable---supplied by a reward model, a teacher model, a simulator, or an estimator fitted to logged data. The class $\mathcal{G}$ encodes hardware and latency constraints at serving time---how many operations and how much memory a single call $g(x)$ may consume. Keeping $R$ and $\mathcal{G}$ separate avoids baking the internal parametric form of $R$ into $\mathcal{G}$ by accident (for instance, forcing a retrieval index to be built strictly from inner-product item embeddings when the true reward is nonlinear). Whenever we do borrow structure from $R$ (such as action embeddings $\phi(a)$ in \cref{sec:surrogate}), we treat that as an explicit optimization choice rather than a hidden constraint on the problem definition.

\subsection{Fast Decision Rules Are Trees}\label{sec:trees}

Any deterministic rule $g(x)$ that cannot inspect all $|\mathcal{A}|$ actions must instead evaluate a small sequence of cheap tests on $x$ and emit an answer. Unrolled, every such fast procedure is a \emph{decision tree}: internal nodes execute cheap tests $\tau_\nu(x)$, edges branch on the outcomes, and leaves hold an action (or a small candidate list to rerank). Hashing is a special case: each hash bit is a binary test, so a $k$-bit hash code is a path of $k$ tests, and nested hash tables form deeper trees.

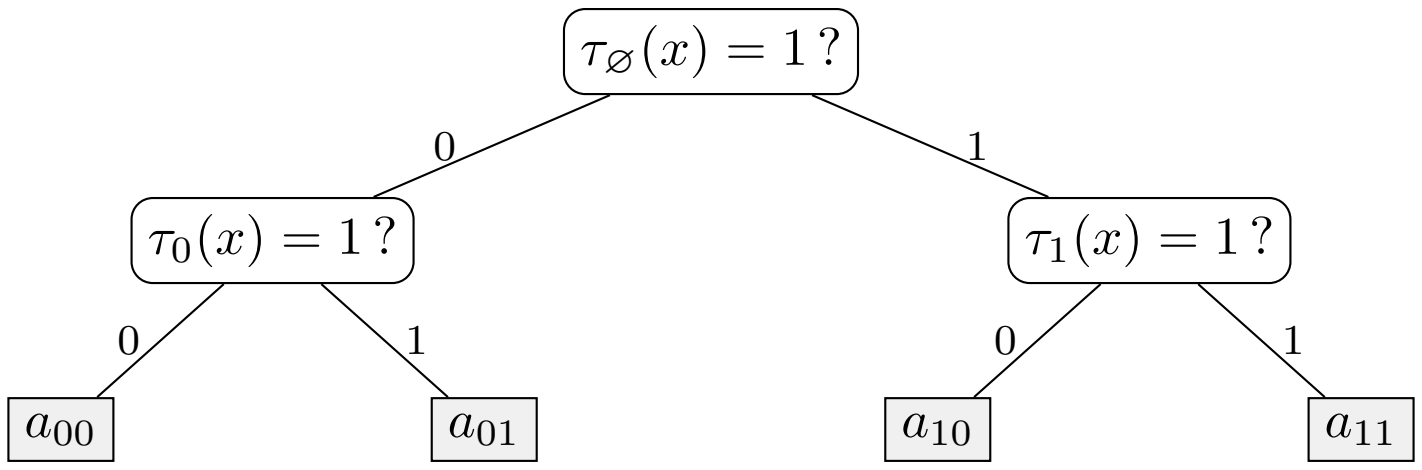
\begin{figure}[tbp]
\centering
\begin{tikzpicture}[level distance=12.5mm,
  level 1/.style={sibling distance=58mm},
  level 2/.style={sibling distance=28mm},
  every node/.style={font=\small},
  test/.style={draw,rounded corners,inner sep=3pt},
  leaf/.style={draw,fill=gray!12,inner sep=3pt}]
 \node[test] {$\tau_\varnothing(x)=1$\,?}
  child {node[test] {$\tau_0(x)=1$\,?}
    child {node[leaf] {$a_{00}$} edge from parent node[left,font=\scriptsize] {$0$}}
    child {node[leaf] {$a_{01}$} edge from parent node[right,font=\scriptsize] {$1$}}
    edge from parent node[left,font=\scriptsize,xshift=-1mm] {$0$}}
  child {node[test] {$\tau_1(x)=1$\,?}
    child {node[leaf] {$a_{10}$} edge from parent node[left,font=\scriptsize] {$0$}}
    child {node[leaf] {$a_{11}$} edge from parent node[right,font=\scriptsize] {$1$}}
    edge from parent node[right,font=\scriptsize,xshift=1mm] {$1$}};
\end{tikzpicture}
\caption{A depth-2 binary decision rule with four leaves. Each internal node evaluates a cheap test $\tau_\nu(x) \in \{0,1\}$; each leaf returns a discrete action $a_b \in \mathcal{A}$. Query cost is bounded by the tree depth $L$, while the space of trees grows combinatorially in $L$, $|\mathcal{X}|$, and $|\mathcal{A}|$.}
\label{fig:tree}
\end{figure}

It is useful to distinguish two kinds of branching in fast discrete rules:
\begin{itemize}
    \item \textbf{Abstract (latent) branches:} Internal tests partition contexts without committing to part of the action; each leaf holds a complete action $a \in \mathcal{A}$ (or a small shortlist), as in tree-based indexes \citep{zhu2018tdm,zhu2019jtm} or hash buckets.
    \item \textbf{Sub-action-selecting branches:} When $a = (a_1,\dots,a_\ell)$ is composite, level $k$ selects sub-action $a_k^* = \argmax_{a_k'} h_k(x, a_{1:k-1}^*, a_k')$ greedily and passes the prefix forward, as in autoregressive LLM decoding or residual semantic IDs \citep{rajput2023tiger,lee2022rqvae}.
\end{itemize}
Even for a tiny problem---$20$ contexts, $1{,}000$ actions, and a depth-1 binary tree---there are $2^{20}\cdot 1000\cdot 999 / 2 \approx 5\times 10^{11}$ distinct rules, and deeper trees or combinatorial actions $a_{1:\ell}$ explode far beyond exhaustive search.

\paragraph{Reward structure and optimization scope.}
Two structural properties of $R(a,x)$ play a central role in the rest of the paper. First, many modern neural rewards evaluate discrete actions through continuous embeddings, $R(a,x) = \tilde{R}(x, \phi(a))$, which makes continuous surrogate optimization possible (\cref{sec:surrogate}). Second, in language generation (\cref{sec:rlhf}), a sequence reward that factors left-to-right ($R(a_{1:\ell},x) = \prod_k R_k(x, a_{1:k})$) admits cheap greedy or beam decoding whenever early factors dominate future completions. A broader three-class taxonomy of reward structures (including list/slate rewards that reduce to sorting) is provided in \cref{sec:three_classes}. Likewise, while incumbent systems frequently avoid direct optimization of $V(g)$ by fitting smooth \emph{predictive proxies} or embedding-coupled similarity indexes (\cref{app:direct_and_indexes}), the remainder of the main body focuses directly on the core optimization contest: surrogate-based optimization using $\nabla_\zeta \tilde{R}$ versus value-only discrete search and policy relaxation.

\section{Surrogate-Based Optimization}\label{sec:surrogate}

Because $a \in \mathcal{A}$ is discrete, $R(a, x)$ has no derivative with respect to $a$. Any continuous parameter $\theta$ indexing a deterministic rule $g_\theta \in \mathcal{G}$ yields a piecewise-constant objective $V(g_\theta)$ whose gradient is zero almost everywhere and undefined on decision boundaries. To bring calculus and automatic differentiation to bear on $R$ itself---rather than merely using derivatives to update a stochastic search distribution (\cref{sec:pr_search})---we must extend $R$ to a continuous domain.

\subsection{Embedding Surrogates, Surrogate \& Snap, STE, and Gumbel-Softmax}\label{sec:ss_def}

Suppose every discrete action $a \in \mathcal{A}$ is assigned a distinct continuous embedding $\phi(a) \in \R^d$ (for a composite action $a = (a_1,\dots,a_l)$, the concatenated token embeddings $\phi(a) = [\phi(a_1);\dots;\phi(a_l)] \in \R^{ld}$), and suppose the reward admits a smooth continuous extension $\tilde{R}(x, \zeta)$ defined for $\zeta \in \R^{ld}$ (or on a compact domain such as the convex hull of $\{\phi(a)\}$) that agrees with $R$ on every real action:
\begin{equation}\label{eq:surrogate_form}
    \tilde{R}\bigl(x, \phi(a)\bigr) = R(a, x) \qquad \forall\, a \in \mathcal{A}.
\end{equation}
This form arises naturally in modern deep learning: in retrieval, $\tilde{R}(x, \zeta)$ is a neural or inner-product relevance scorer evaluated at an item vector $\zeta$; in language models, both a reward model and $\log\pi_{\mathrm{LM}}$ accept continuous input embeddings $\zeta_{1:\ell}$ directly at their input embedding layer (\cref{sec:rlhf}). What \eqref{eq:surrogate_form} supplies that a lookup table of $R(a,x)$ values cannot is a directional derivative $\nabla_\zeta \tilde{R}(x, \zeta)$: one backward pass tells us how the reward changes simultaneously along all $ld$ continuous directions.

\paragraph{The Surrogate and Snap (S\&S) algorithm.}
Given a parametric continuous rule $\zeta_\theta: \mathcal{X} \to \R^{ld}$ (or a per-context latent point $\zeta \in \R^{ld}$ when optimizing one context or tree leaf), S\&S proceeds in three stages:
\begin{enumerate}
    \item \textbf{Surrogate optimization.} Maximize the smooth surrogate objective $F(\theta) = \E_{x \sim P}[\tilde{R}(x, \zeta_\theta(x))]$ by ordinary continuous optimization (e.g., SGD, Adam, or L-BFGS) using the exact gradient
    \begin{equation}\label{eq:ss_grad}
        \nabla_\theta F(\theta) = \E_{x \sim P}\Bigl[J_{\zeta_\theta}(x)^\top \nabla_\zeta \tilde{R}(x, \zeta)\big|_{\zeta = \zeta_\theta(x)}\Bigr],
    \end{equation}
    where $J_{\zeta_\theta}(x)$ is the Jacobian of $\zeta_\theta$ with respect to $\theta$. No straight-through approximation and no Monte Carlo sampling over actions are used.
    \item \textbf{Snap.} Map the continuous output back to a discrete action via nearest-neighbour projection:
    \begin{equation}\label{eq:snap}
        g_\theta(x) = \snap\bigl(\zeta_\theta(x)\bigr) \coloneqq \argmin_{a \in \mathcal{A}} \bigl\|\zeta_\theta(x) - \phi(a)\bigr\|_2,
    \end{equation}
    breaking ties deterministically. Because $\phi$ is injective, $\snap(\phi(a)) = a$, and for composite actions $a = (a_1,\dots,a_l)$ Euclidean snapping factors independently per coordinate block. At inference time, sublinear nearest-neighbour indexes execute \eqref{eq:snap} cheaply (\cref{app:lsh_hnsw}).
    \item \textbf{Local discrete search (optional).} Starting from the snapped action $a^{(0)} = \snap(\zeta_\theta(x))$, evaluate the \emph{exact} discrete reward $R(a, x)$ over a local neighbourhood (for example, top-$m$ nearest candidates or one-block coordinate search) and keep the best action found.
\end{enumerate}

\paragraph{Keeping the surrogate bounded: the convex hull.}
An unconstrained surrogate $\tilde{R}(x, \zeta)$ need not attain a maximum on $\R^{ld}$---for example, a linear reward $u(x)^\top \zeta$ or a log-likelihood term $h_k^\top \zeta_k$ grows without bound as $\|\zeta\| \to \infty$. Restricting each block $\zeta_i$ to the compact convex hull of the action embeddings,
\begin{equation}\label{eq:hull}
    \zeta_i = \sum_{t=1}^{V} y_{i,t}\,\phi(t), \qquad y_i = \operatorname{softmax}(s_i / T) \in \Delta^{V-1},
\end{equation}
guarantees that a continuous surrogate attains a maximum and prevents iterates from drifting far outside the region spanned by real embeddings. Crucially, here $y_i$ is merely a deterministic coordinate system on the hull: nothing is sampled, no expectation over actions is taken, and no stochastic policy is invoked.

\paragraph{Why S\&S is generally heuristic---and when it is exact.}
Even when $\zeta^*(x) = \argmax_\zeta \tilde{R}(x, \zeta)$ is found exactly, snapping does not in general solve $\max_{a \in \mathcal{A}} R(a, x)$ for three reasons: (i) the true snapped value $\zeta \mapsto \tilde{R}(x, \phi(\snap(\zeta)))$ is piecewise constant and agrees with $\tilde{R}(x, \zeta)$ only at action points $\phi(a)$; (ii) the nearest action embedding to $\zeta^*(x)$ need not have the highest reward when $\tilde{R}$ is anisotropic or asymmetric (e.g., in 1D with actions at $\{0, 1, 3\}$ and $\tilde{R}(\zeta) = -(\zeta - 1.9)^2$ for $\zeta \le 1.9$ versus $-0.01(\zeta - 1.9)^2$ for $\zeta > 1.9$, the nearest action to $1.9$ is $1$ with $\tilde{R}(1) = -0.81$, whereas the best action is $3$ with $\tilde{R}(3) = -0.0121$); and (iii) unconstrained surrogates may lack a finite maximizer. S\&S is \emph{exact} in one important special case: when $\tilde{R}(x, \zeta) = u(x)^\top \zeta$ is linear in $\zeta$ and $\zeta$ is constrained either to the convex hull (where the maximum lies at a vertex) or to the unit sphere with unit-norm embeddings (where Euclidean snapping coincides with maximum inner product search). Outside such special cases, S\&S trades faithfulness for derivative information, and the resulting \emph{snap loss} is the central quantity our experiments measure.

\paragraph{Connections to STE and Gumbel-Softmax.}
Both the straight-through estimator \citep[STE;][]{bengio2013ste} and Gumbel-Softmax \citep[GS;][]{jang2017gumbel,maddison2017concrete} belong to the same embedding-surrogate family (see \cref{tab:method_classes} in \cref{app:direct_and_indexes}), differing from S\&S solely in \emph{where a snap is placed inside the optimization loop} (\cref{fig:algs_ste_ss,tab:snaps}):
\begin{itemize}
    \item \textbf{Straight-Through Estimator (gradient at the action).} On every step, STE snaps $\zeta_t$ to $a_t = \snap(\zeta_t)$, evaluates $\nabla_\zeta \tilde{R}$ at the \emph{action embedding} $\phi(a_t)$ rather than at $\zeta_t$, and passes that gradient straight back to $\zeta_t$ as if $\snap$ were the identity. Evaluating $R$ at real actions avoids extrapolating $\tilde{R}$ between embeddings, but yields a piecewise-constant vector field that is discontinuous across snap boundaries and has no stopping signal unless $\phi(a_t)$ itself is a stationary point of $\tilde{R}$.
    \item \textbf{Gumbel-Softmax (relaxed stochastic soft snap).} Given logits $\alpha \in \R^V$ and i.i.d.\ Gumbel noise $G_b$, GS forms a temperature-$T$ soft mixture $y = \operatorname{softmax}((\alpha + G)/T)$ and evaluates $\tilde{R}$ at the blended embedding $\bar{e} = \sum_b y_b \phi(b)$ inside the convex hull, differentiating pathwise via $\frac{\partial}{\partial \alpha_a}\tilde{R}(\bar{e}) = \frac{y_a}{T}(\phi(a)-\bar{e})^\top \nabla_\zeta \tilde{R}(\bar{e})$. If logits are tied to a latent point via $\alpha_b = -\|\zeta - \phi(b)\|^2 / \tau$, GS reduces to a stochastic, kernel-weighted soft snap of $\zeta$ (\cref{app:gs}).
\end{itemize}

\begin{figure}[tbp]
\centering
\small
\begin{minipage}[t]{0.48\textwidth}
\textbf{A.\ Snap on every iteration (STE)}
\begin{algorithmic}[1]
 \State initialize $\zeta_0 \in \R^d$
 \For{$t = 0,\dots,T-1$}
  \State $a_t \leftarrow \snap(\zeta_t)$
  \State $v_t \leftarrow \tilde{R}(x, \phi(a_t))$ \Comment{exact $R$}
  \State keep $a_t$ if $v_t$ is best so far
  \State $\zeta_{t+1} \leftarrow \zeta_t + \eta\,\nabla_\zeta \tilde{R}(x, \zeta)\big|_{\zeta = \phi(a_t)}$
 \EndFor
 \State \Return last snap $a_T$ (or best $a$ kept)
\end{algorithmic}
\end{minipage}\hfill
\begin{minipage}[t]{0.48\textwidth}
\textbf{B.\ Snap at completion (S\&S)}
\begin{algorithmic}[1]
 \State initialize $\zeta_0 \in \R^d$
 \For{$t = 0,\dots,T-1$}
  \State \phantom{$a_t \leftarrow$}\emph{no snap in loop}
  \State \phantom{$v_t \leftarrow$}\emph{no discrete check}
  \State \phantom{keep}\emph{nothing to keep}
  \State $\zeta_{t+1} \leftarrow \zeta_t + \eta\,\nabla_\zeta \tilde{R}(x, \zeta)\big|_{\zeta = \zeta_t}$
 \EndFor
 \State $a \leftarrow \snap(\zeta_T)$ \Comment{optional local search}
 \State \Return $a$
\end{algorithmic}
\end{minipage}
\caption{Side-by-side comparison of STE (gradient at the action) and S\&S (gradient at the continuous point) for a single context or tree leaf $F(\zeta) = \E_{x \in S}[\tilde{R}(x,\zeta)]$. Keeping the best exact $R$ seen during iteration is an optional discrete-check ingredient that can be attached to either loop.}
\label{fig:algs_ste_ss}
\end{figure}

\begin{table}[tbp]
\centering\footnotesize
\setlength{\tabcolsep}{4.5pt}
\begin{tabular}{@{}p{3.9cm}p{3.9cm}p{4.4cm}p{2.3cm}@{}}
\toprule
Method & Snap inside loop & Derivative read at & Uses $\nabla_\zeta \tilde{R}$? \\
\midrule
Surrogate \& Snap (S\&S) & none (final snap only) & continuous point $\zeta$ & yes \\
Straight-Through (STE) & hard snap & action embedding $\phi(\snap(\zeta))$ & yes \\
Gumbel-Softmax (GS) & relaxed randomized soft snap & blended hull point $\bar{e}$ & yes \\
Policy Relaxation (REINFORCE / GRPO) & randomized sample from $\pi_\theta$ & $\nabla_\theta \log \pi_\theta$ (score function) & no (values only) \\
\bottomrule
\end{tabular}
\caption{Comparison of surrogate-based methods and policy relaxation by where the snap is placed and how derivatives enter. All four produce a discrete rule at deployment.}
\label{tab:snaps}
\end{table}

\subsection{Vector Fields: S\&S versus STE and Gumbel-Softmax}\label{sec:vector_fields}

To visualize how S\&S and STE behave on the same reward surface, we inspect a single tree leaf (or single context) $F(\zeta)$ in $d=2$ with four actions $\{\phi(a_0),\dots,\phi(a_3)\}$, first on a strictly concave unimodal quadratic and then on a four-maximum quartic.

\begin{figure}[tbp]
\centering
\includegraphics[width=\textwidth]{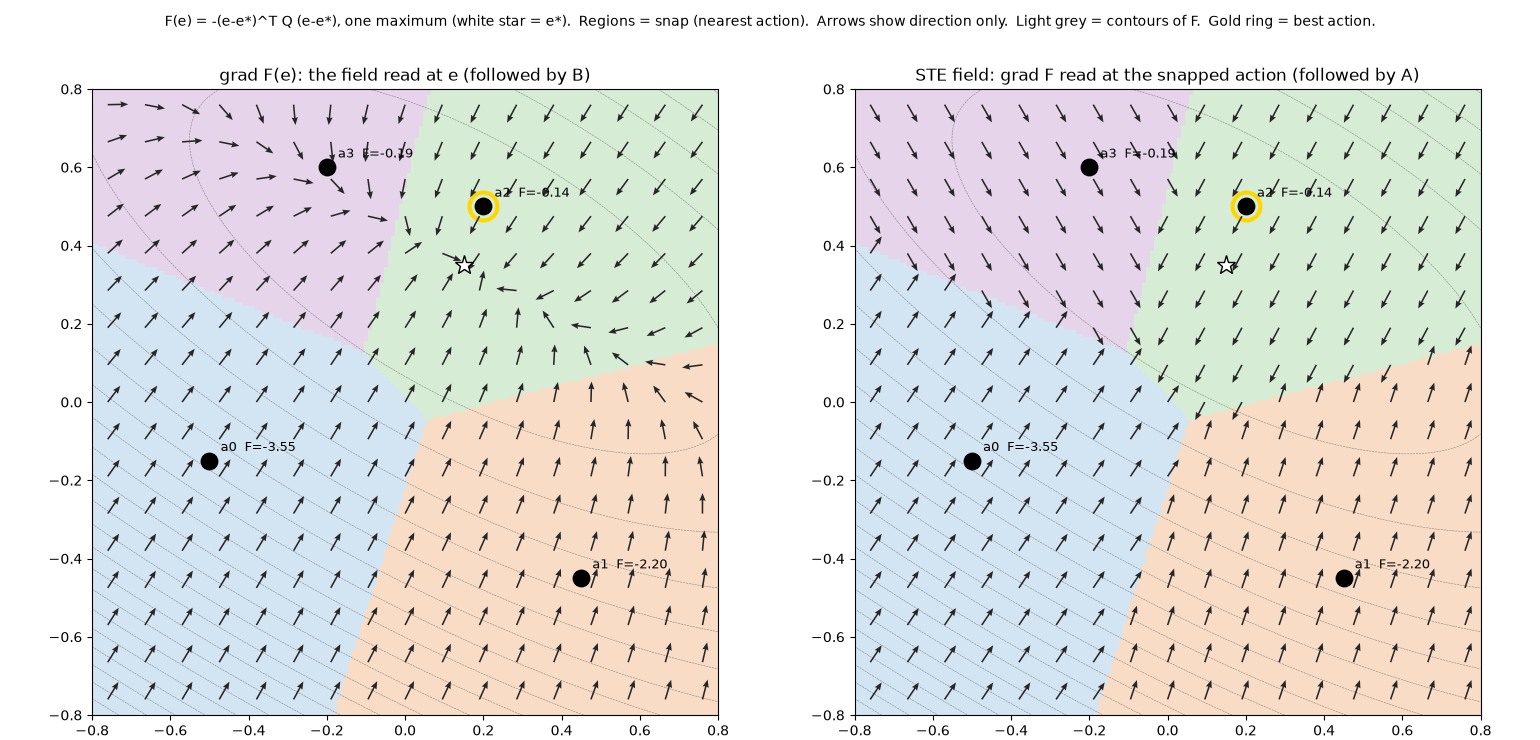}
\caption{Vector fields on a unimodal concave quadratic $F$ ($d=2$, four actions; white star = $\zeta^*$, gold ring = best action $a_2$, shaded cells = Voronoi snap regions; plots denote $\zeta$ as $e$). \emph{Left:} S\&S field $\nabla F(\zeta)$ is smooth and points directly to $\zeta^*$. \emph{Right:} STE field $\nabla F(\phi(\snap(\zeta)))$ is piecewise constant and jumps across snap boundaries.}
\label{fig:ufield}
\end{figure}

\begin{figure}[tbp]
\centering
\includegraphics[width=\textwidth]{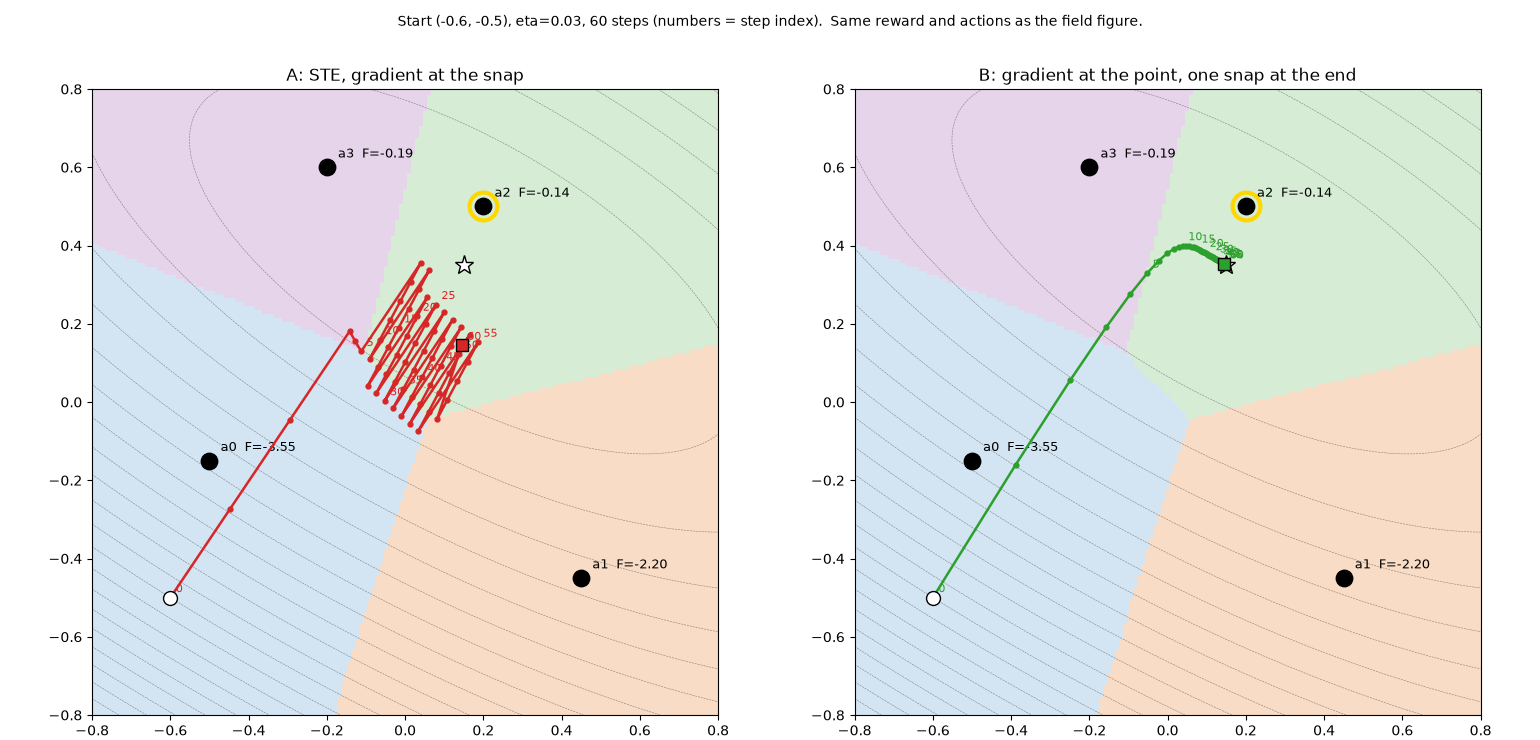}
\caption{Trajectories on the unimodal quadratic of \cref{fig:ufield} from $(-0.6,-0.5)$ ($\eta=0.03$, $60$ steps). \emph{Left:} STE crosses into $a_2$'s cell and chatters across the boundary. \emph{Right:} S\&S climbs smoothly to $\zeta^*$ and snaps to $a_2$.}
\label{fig:utraj}
\end{figure}

\paragraph{Unimodal concave quadratic.}
Let $F(\zeta) = -(\zeta - \zeta^*)^\top Q (\zeta - \zeta^*)$ with anisotropic $Q$ (eigenvalues $1$ and $6$, rotated by $30^\circ$) and $\zeta^* = (0.15, 0.35)$, where the nearest action $a_2$ is also the unique discrete optimum. \Cref{fig:ufield,fig:utraj} plot the two vector fields and trajectories from $(-0.6, -0.5)$ ($\eta = 0.03$, $60$ steps). S\&S follows the smooth field $\nabla F(\zeta)$, converges directly to $\zeta^*$, and snaps to $a_2$ from $100\%$ of grid starts. By contrast, STE follows a field that is constant inside each Voronoi cell and discontinuous on cell borders: it crosses into the region of $a_2$, reads the nonzero gradient at $\phi(a_2)$, gets pushed back across the boundary, and chatters indefinitely. Across a $41\times 41$ grid of starts, STE's final snap succeeds on $81\%$ of starts (rising to $100\%$ only if the best exact $R$ visited along the trajectory is kept).

Repeating this experiment across $300$ random concave quadratics (random rotation, eigenvalues in $[1,10]$, random $\zeta^* \in [-0.5,0.5]^2$, $200$ steps, $\eta = 0.2/\lambda_{\max}$), the nearest action to $\zeta^*$ is the discrete optimum in $90\%$ of draws. S\&S returns the exact optimum from $100\%$ of starts on those $90\%$ of draws and $0\%$ on the remaining $10\%$ (pure snap loss). STE's last snap succeeds on only $66\%$ of starts in the first group and $32\%$ in the second; keeping the best exact evaluation seen lifts STE to $100\%$ and $85\%$ respectively. Thus STE improves over S\&S only on the $10\%$ of draws with snap loss, and only because boundary chattering happens to visit neighbouring actions that are screened by exact $R$---an ingredient equally available to S\&S via local post-snap search.

\begin{figure}[tbp]
\centering
\includegraphics[width=\textwidth]{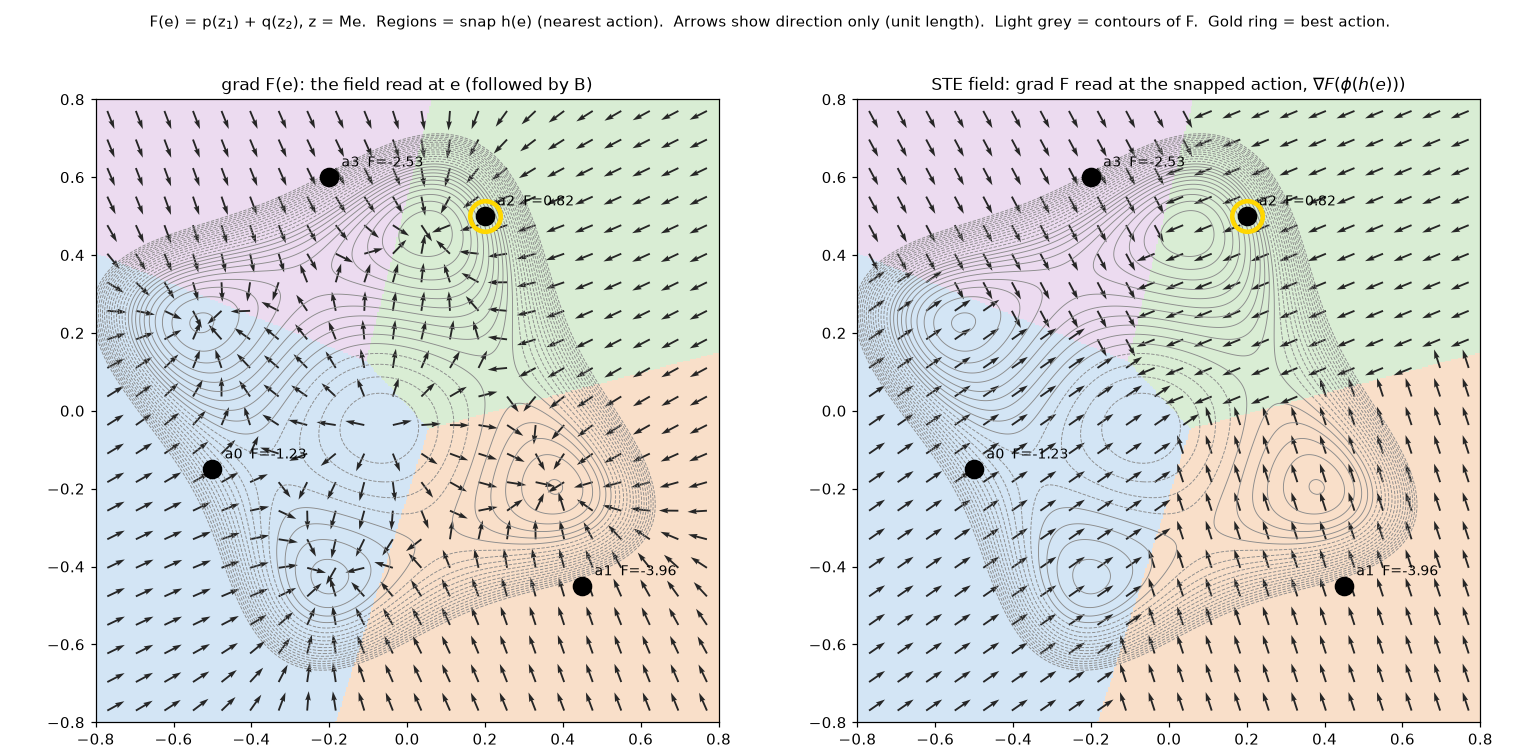}
\caption{Vector fields for the four-maximum quartic $F(\zeta)=p_1((M\zeta)_1)+p_2((M\zeta)_2)$ ($d=2$, four actions; gold ring = best action $a_2$). \emph{Left:} smooth S\&S field $\nabla F(\zeta)$. \emph{Right:} piecewise-constant STE field $\nabla F(\phi(\snap(\zeta)))$.}
\label{fig:poly_field}
\end{figure}

\begin{figure}[tbp]
\centering
\includegraphics[width=\textwidth]{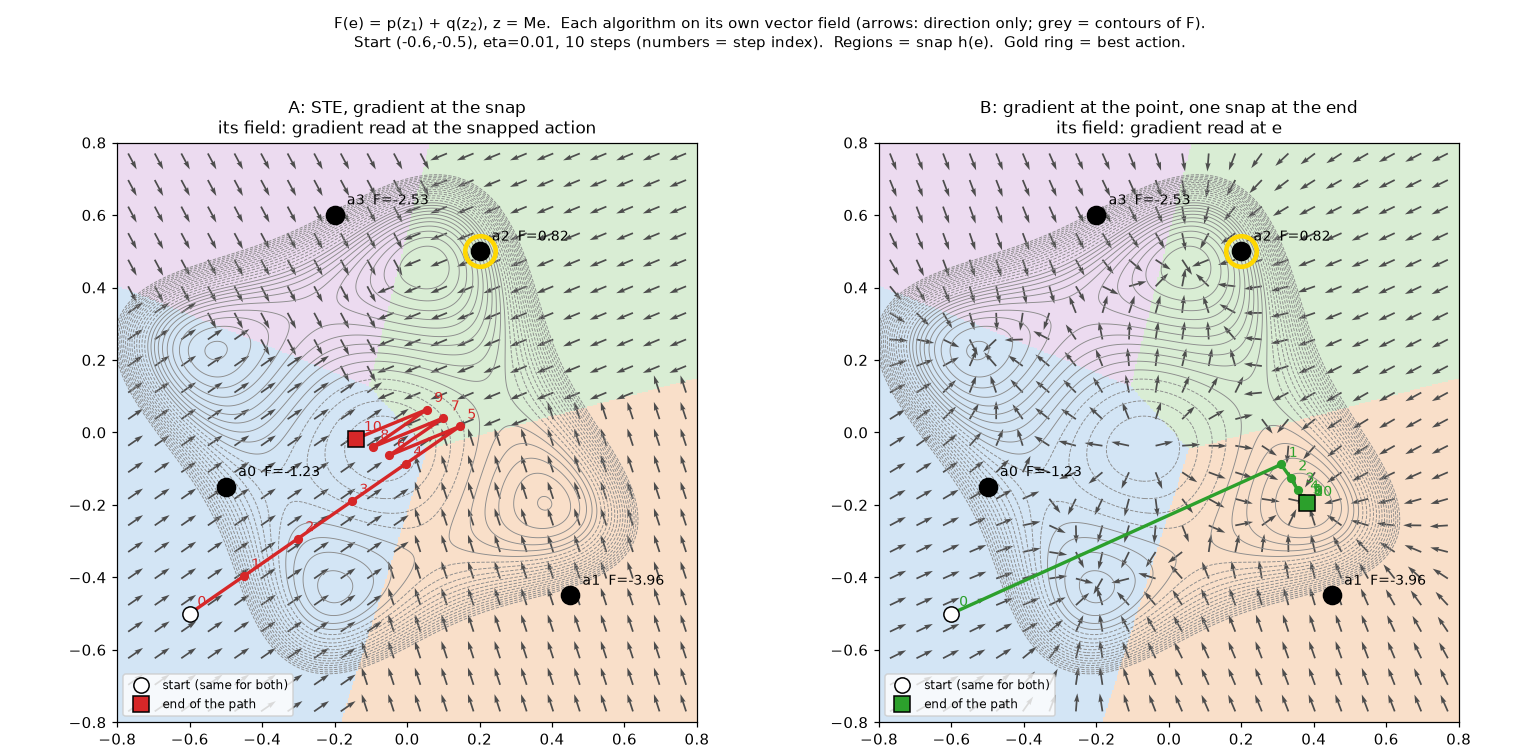}
\caption{Trajectories on the four-maximum quartic from $(-0.6,-0.5)$ ($\eta=0.01$, $10$ steps). \emph{Left:} STE crosses into $a_2$'s cell at step $5$ and oscillates across the boundary, ending in $a_0$ unless exact $R$ is tracked. \emph{Right:} S\&S climbs to a decoy local peak in $a_1$'s cell and snaps to the worst action.}
\label{fig:poly_traj}
\end{figure}

\paragraph{Multimodal four-peak quartic.}
We next add multiple local optima via $F(\zeta) = p_1((M\zeta)_1) + p_2((M\zeta)_2)$, where $p_1, p_2$ are quartics with negative leading coefficients and $M$ is non-diagonal, producing four local peaks (\cref{fig:poly_field,fig:poly_traj}; full $161\times 161$ basin maps appear in \cref{app:basins}). From $(-0.6,-0.5)$ ($\eta=0.01$, $10$ steps), S\&S jumps into the nearest local peak in the region of $a_1$ and snaps to the worst action, illustrating that non-convex surrogate optimization can trap S\&S in a decoy basin. Meanwhile STE marches linearly across $a_0$'s cell, enters $a_2$'s cell at step $5$, and chatters across the $a_0/a_2$ border, ending in $a_0$ (succeeding only if the exact discrete check keeps $a_2$). Across all $161\times 161$ starts (\cref{fig:basin}), last-snap success is $30.5\%$ for S\&S and $35.7\%$ for STE, whereas keeping the best exact value visited raises STE to $99.8\%$ simply because with only four actions a wandering iterate traverses almost the entire action set.

\paragraph{Gumbel-Softmax as a soft snap.}
A noise-free analysis of Gumbel-Softmax on the same unimodal quadratic (\cref{app:gs}) reveals a complementary trade-off. With free logits $\alpha$ and $\pi = \operatorname{softmax}(\alpha)$, gradient ascent on $F(\bar{e}(\alpha))$ moves the blended embedding by $\Delta\bar{e} = \eta\, C\,\nabla F(\bar{e})$, where
\begin{equation}\label{eq:gs_cov}
    C = \sum_{a=1}^{V} \pi_a^2 \bigl(\phi(a)-\bar{e}\bigr)\bigl(\phi(a)-\bar{e}\bigr)^\top \succeq 0.
\end{equation}
Because $C \succeq 0$, the update remains an ascent direction inside the convex hull, preventing unbounded drift; however, as $\pi$ concentrates near any vertex (or if a logit starts very negative), $C$ shrinks toward zero and blocks recovery (\cref{fig:hull}). Similarly, when logits are tied to $\zeta$ by squared distance $-\|\zeta-\phi(a)\|^2/\tau$, high temperature $\tau = 1$ aligns well with $\nabla F(\zeta)$ (median cosine $0.97$, $0\%$ saturated grid points) only by blurring $\bar{e}$ toward the action centroid, whereas low temperature $\tau = 0.01$ approaches the true snap only at the price of vanishing gradients over $89\%$ of the plane (\cref{tab:gs_tau}). In both regimes, S\&S over the continuous point (or deterministic hull) avoids both STE's boundary chattering and GS's temperature--saturation dilemma.

\subsection{Quadratic, Softplus, and Multivariate Quartic Toys and Scaling Benchmarks}\label{sec:h1h2_toys}

We now move from $l=1$ to structured multi-slot actions $a = (a_1,\dots,a_l) \in \{1,\dots,V\}^l$ with concatenated embeddings $\zeta(a) = [\phi(a_1);\dots;\phi(a_l)] \in \R^{ld}$, where ground-truth enumeration over all $V^l$ actions is still tractable so we can measure exact snap loss, optimizer failure, and post-snap local search across controlled problem dials.

\paragraph{Analytic quadratic family and snap taxonomy.}
Consider the quadratic surrogate
\begin{equation}\label{eq:quad_toy}
    \tilde{R}_{\mathrm{quad}}(x, \zeta) = -\bigl(\zeta - \mu(x)\bigr)^\top M(x)\,\bigl(\zeta - \mu(x)\bigr), \qquad M(x) \succ 0,
\end{equation}
with $R(a, x) = \tilde{R}_{\mathrm{quad}}(x, \zeta(a))$. Here $M(x)$ couples the $l$ sub-actions through off-diagonal blocks $M_{ij}$ and introduces metric anisotropy controlled by its condition number $\kappa$. The continuous optimum is analytic, $\zeta^*(x) = \mu(x)$ with $\tilde{R}=0$ (and for a linear rule $\zeta = Wx$, weighted least squares solves $\max_W \E_x \tilde{R}$ in closed form), while the discrete optimum $g^\star(x)$ is the action nearest to $\mu(x)$ in the \emph{$M(x)$-metric}, which Euclidean snapping cannot represent with a single context-independent index. Worked low-dimensional quadratic illustrations (including a $V=4, d=2$ worked table and the unwarped $d=1, V=8$ contours) are collected in \cref{app:pr_baselines}.

To classify how useful S\&S is both standalone and as a seed for local discrete search, define the normalized regret $\rho = (R^\star - R(\text{snap})) / (R^\star - \bar{R})$ relative to the best-minus-mean gap, a tolerance $\delta = 0.05$, and steepest ascent over the one-block neighbourhood (changing one sub-action at a time, $l(V-1)$ neighbours per step). Every snapped point falls into one of five mutually exclusive classes:
\begin{enumerate}
    \item[(a)] \textbf{Optimal} (or near-zero regret): snap hits $g^\star(x)$;
    \item[(b)] \textbf{Good standalone:} $\rho \le \delta$, though one-block search does not reach $g^\star$;
    \item[(c)] \textbf{Good seed:} $\rho > \delta$, yet one-block search started at the snap reaches $g^\star$;
    \item[(d)] \textbf{Both (b) and (c):} $\rho \le \delta$ and one-block search reaches $g^\star$;
    \item[(e)] \textbf{Poor starting place:} $\rho > \delta$ and one-block search fails to reach $g^\star$.
\end{enumerate}

\begin{figure}[tbp]
\centering
\includegraphics[width=\linewidth]{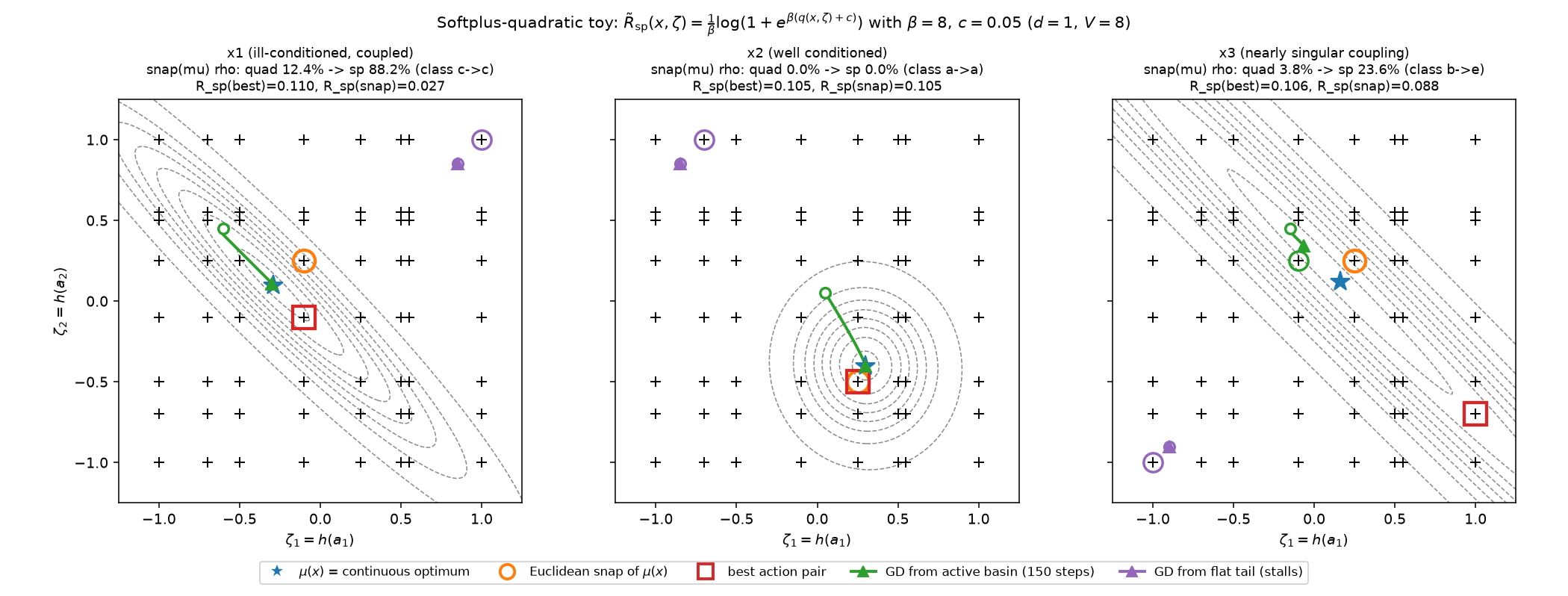}
\caption{Softplus-quadratic ($\beta=8, c=0.05$) on contexts $x_1, x_2, x_3$ ($d=1, V=8$) with $150$ steps of plain GD from an active-basin start (green) and a flat-tail start (purple). Softplus stalls plain GD in the tails ($\|\zeta-\mu\|\approx 1.37$--$1.70$) and inflates snap regret ($12.4\%\to 88.2\%$ on $x_1$; $3.8\%\to 23.6\%$ on $x_3$).}
\label{fig:softplus}
\end{figure}

\begin{figure}[tbp]
\centering
\includegraphics[width=\linewidth]{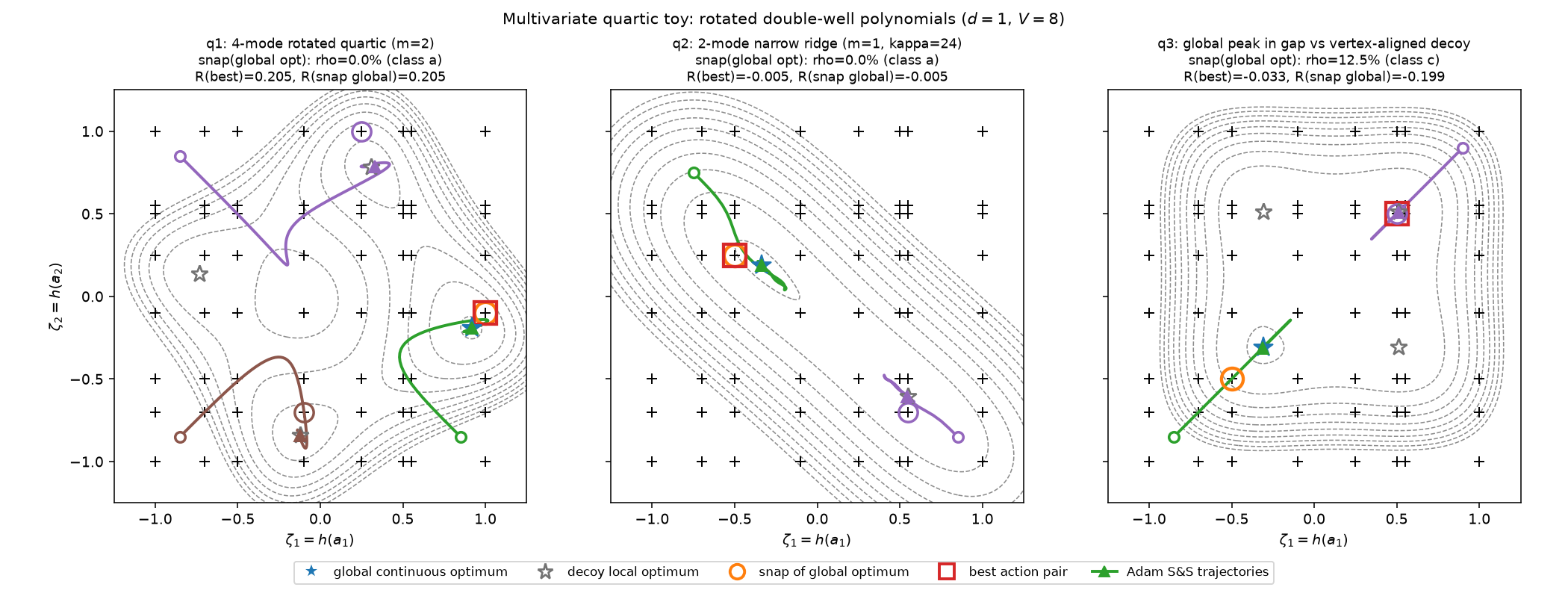}
\caption{Rotated multivariate quartic toy ($d=1, V=8$) with Adam S\&S ($120$ steps). Blue star = global continuous maximum; hollow stars = decoy local maxima; orange circle = global-peak snap; red square = true discrete optimum. Panels show 4-mode basin trapping ($q_1$), narrow coupled ridge ($q_2$), and a vertex-aligned decoy peak beating the global continuous peak ($q_3$).}
\label{fig:quartic}
\end{figure}

\paragraph{Non-quadratic extensions: softplus-quadratic and rotated multivariate quartics.}
To move beyond closed-form strictly concave quadratics while keeping exact discrete ground truth ($O(V^l)$), we introduce two non-quadratic families:
\begin{enumerate}
    \item \textbf{Softplus-quadratic.} With $q(x,\zeta) = -(\zeta - \mu(x))^\top M(x)(\zeta - \mu(x)) \le 0$ normalized so $\operatorname{tr}(M(x))=2$, define
    \begin{equation}\label{eq:softplus}
        \tilde{R}_{\mathrm{sp}}(x, \zeta) = \frac{1}{\beta}\log\!\Bigl(1 + \exp\bigl(\beta(q(x,\zeta)+c)\bigr)\Bigr), \qquad \nabla_\zeta \tilde{R}_{\mathrm{sp}} = \sigma\bigl(\beta(q+c)\bigr)\nabla_\zeta q.
    \end{equation}
    Monotonicity preserves $\mu(x)$ and $g^\star(x)$, but removes closed forms for parametric rules and creates two new hazards illustrated on three $d=1, l=2, V=8$ contexts ($x_1$: coupled anisotropic ridge; $x_2$: well-conditioned agreeing case; $x_3$: extreme ridge with $\kappa=199$; see \cref{fig:softplus} and unwarped quadratic contours in \cref{fig:d1}): \emph{flat-tail stalling} (plain GD freezes outside the active basin where $\sigma(\beta(q+c)) \approx 0$) and \emph{snap-regret inflation} (squashing bad actions toward $0$ turns the peak into a narrow needle, inflating exact-snap regret from $12.4\% \to 88.2\%$ on $x_1$ and $3.8\%\text{ (class b)} \to 23.6\%\text{ (class e)}$ on $x_3$).
    \item \textbf{Rotated multivariate quartic.} Let $u = Q(x)^\top (\zeta - \mu(x)) \in \R^{ld}$ for orthogonal $Q(x) \in O(ld)$ and eigenvalues $\lambda_j > 0$ ($\sum_j \lambda_j = 2$, ratio $\kappa$), and set
    \begin{equation}\label{eq:quartic}
        \tilde{R}_{\mathrm{q4}}(x, \zeta) = \sum_{j=1}^{ld} \lambda_j\, p_j(u_j), \qquad
        p_j(u) = \begin{cases}
            -\dfrac{1}{2r_j^2}(u^2 - r_j^2)^2 + \gamma_j u, & j \in \mathcal{M},\\[6pt]
            -u^2, & j \notin \mathcal{M},
        \end{cases}
    \end{equation}
    where $|\mathcal{M}| = m$ double-well axes ($|\gamma_j| < \frac{4}{3\sqrt{3}} r_j$) yield $2^m$ coupled local maxima inside $[-1,1]^{ld}$ while preserving analytic exact local/global continuous optima via $m$ scalar cubics. This cleanly separates continuous basin trapping from snap loss (\cref{fig:quartic}): in $q_3$, the \emph{global} continuous peak sits in a sparse gap ($\rho = 12.5\%$), whereas a slightly lower \emph{decoy} peak sits on a dense cluster and snaps directly to the true discrete optimum.
\end{enumerate}

\begin{figure}[tbp]
\centering
\includegraphics[width=\linewidth]{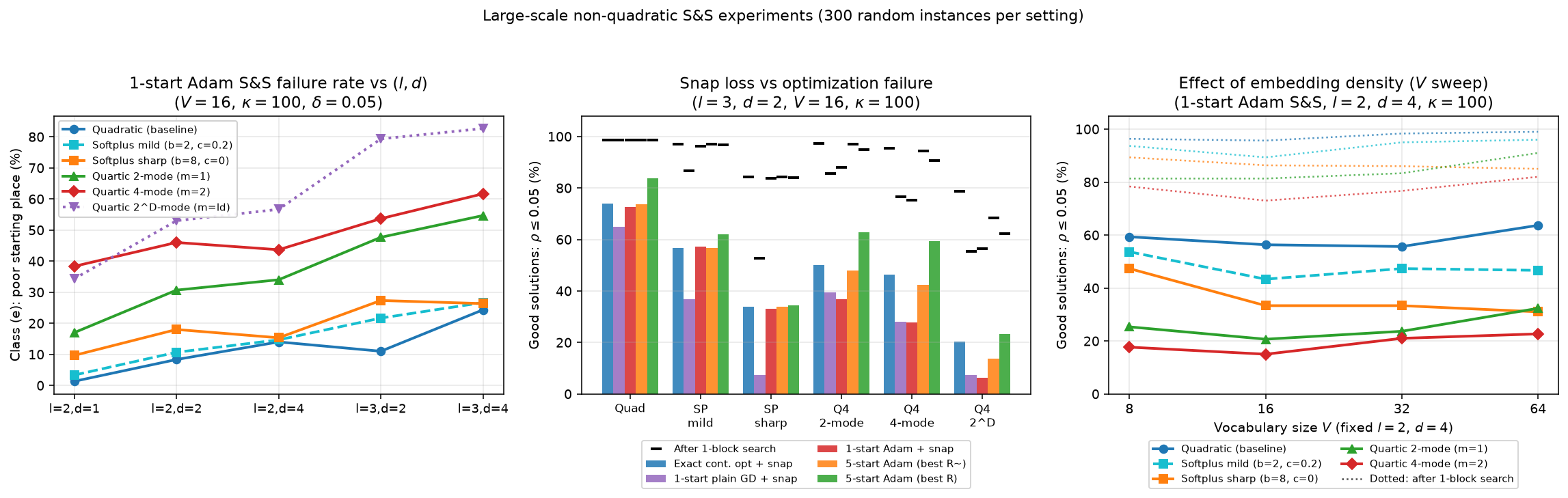}
\caption{Large-scale non-quadratic S\&S sweep ($300$ draws/setting, $\kappa=100, \delta=0.05$). \emph{Left:} class~(e) rate for $1$-start Adam across $(l,d)$ at $V=16$. \emph{Middle:} decomposition of snap loss (\texttt{Exact-opt}) versus optimization failure (\texttt{GD-1}, \texttt{Adam-1}, \texttt{Adam-5 ($R$)}) at $l=3, d=2, V=16$; black ticks show good rates after one-block search. \emph{Right:} vocabulary density sweep $V \in \{8,16,32,64\}$ at $l=2, d=4$ (solid: pre-search; dotted: post-search).}
\label{fig:nonquad_scale}
\end{figure}

\paragraph{Large-scale $(l, d, V, \kappa)$ benchmark sweep.}
We evaluate five S\&S procedures across $(l,d) \in \{(2,1),(2,2),(2,4),(3,2),(3,4)\}$ at $V=16$, $\kappa \in \{10, 100\}$, $300$ random draws per setting, plus a vocabulary-density sweep $V \in \{8, 16, 32, 64\}$ at $l=2, d \in \{2,4\}$: snapping the exact continuous global optimum (\texttt{Exact-opt}), $1$-start plain GD (\texttt{GD-1}, $150$ steps), $1$-start Adam (\texttt{Adam-1}, $150$ steps), and $5$-start Adam selecting the best snapped exact reward (\texttt{Adam-5 ($R$)}). \Cref{tab:nonquad,fig:nonquad_scale} summarize the $\kappa=100$ benchmark.

\begin{table}[tbp]
\centering\footnotesize
\setlength{\tabcolsep}{4.5pt}
\begin{tabular}{@{}llccccc@{}}
\toprule
$(l,d)$ & Family & Exact-opt & GD-1 & Adam-1 & Adam-1 & Adam-5 ($R$) \\
($V=16,\kappa=100$) & & good ($\to$search) & good (opt fail) & good ($\to$search) & class (e) & good ($\to$search) \\
\midrule
$(2,1)$ & Quadratic       & 96.7\%$\to$100.0\% & 95.0\% (0.7\%)  & 95.0\%$\to$100.0\% &  1.3\% & 98.3\%$\to$100.0\% \\
        & Softplus sharp  & 70.0\%$\to$97.3\%  & 31.0\% (30.7\%) & 67.7\%$\to$95.7\%  &  9.7\% & 72.3\%$\to$97.3\%  \\
        & Quartic $m=1$   & 83.3\%$\to$99.3\%  & 63.0\% (23.7\%) & 65.3\%$\to$96.7\%  & 17.0\% & 89.7\%$\to$99.7\%  \\
        & Quartic $m=2$   & 69.7\%$\to$96.3\%  & 37.0\% (45.3\%) & 39.7\%$\to$96.0\%  & 38.3\% & 88.0\%$\to$97.7\%  \\
\addlinespace[3pt]
$(3,2)$ & Quadratic       & 74.0\%$\to$98.7\%  & 65.0\% (1.3\%)  & 72.7\%$\to$98.7\%  & 11.0\% & 83.7\%$\to$98.7\%  \\
        & Softplus mild   & 56.7\%$\to$97.0\%  & 36.7\% (7.3\%)  & 57.3\%$\to$96.3\%  & 21.7\% & 62.0\%$\to$96.7\%  \\
        & Softplus sharp  & 34.0\%$\to$84.3\%  &  7.3\% (57.0\%) & 33.0\%$\to$83.7\%  & 27.3\% & 34.3\%$\to$84.0\%  \\
        & Quartic $m=1$   & 50.0\%$\to$97.3\%  & 39.3\% (31.3\%) & 36.7\%$\to$88.0\%  & 47.7\% & 62.7\%$\to$95.0\%  \\
        & Quartic $m=2$   & 46.3\%$\to$95.3\%  & 28.0\% (55.7\%) & 27.7\%$\to$75.3\%  & 53.7\% & 59.3\%$\to$90.7\%  \\
        & Quartic $m=ld$  & 20.3\%$\to$78.7\%  &  7.3\% (92.0\%) &  6.3\%$\to$56.3\%  & 79.3\% & 23.3\%$\to$62.3\%  \\
\addlinespace[3pt]
$(3,4)$ & Quadratic       & 55.7\%$\to$96.3\%  & 31.0\% (20.3\%) & 52.7\%$\to$96.0\%  & 24.3\% & 59.3\%$\to$96.3\%  \\
        & Softplus sharp  & 30.7\%$\to$81.0\%  &  1.7\% (84.7\%) & 30.7\%$\to$81.0\%  & 26.3\% & 30.7\%$\to$81.0\%  \\
        & Quartic $m=2$   & 20.3\%$\to$78.3\%  & 10.7\% (53.3\%) & 14.0\%$\to$68.7\%  & 61.7\% & 30.0\%$\to$79.7\%  \\
        & Quartic $m=ld$  &  8.7\%$\to$64.3\%  &  0.7\% (99.0\%) &  2.3\%$\to$41.0\%  & 82.7\% &  5.3\%$\to$50.0\%  \\
\bottomrule
\end{tabular}
\caption{Fraction of ``good'' S\&S solutions ($\rho \le 0.05$, before $\to$ after one-block steepest ascent) and class~(e) rate over $300$ random draws per setting at $V=16, \kappa=100$. ``opt fail'' is the share of runs failing to reach the continuous global optimum.}
\label{tab:nonquad}
\end{table}

Four empirical lessons emerge that together make a strong case for S\&S---and clarify its boundaries:
\begin{enumerate}
    \item \textbf{S\&S delivers strong standalone accuracy and excels as a warm-start seed for local search.} Even under severe anisotropy ($\kappa=100$) and $V^l = 4{,}096$ discrete actions at $(l,d)=(3,4)$, S\&S paired with one-block local search reaches near-optimal solutions ($\rho \le 0.05$) on $96.0\%$--$100.0\%$ of quadratic problems, $81.0\%$--$97.3\%$ of sharp softplus problems, and $79.7\%$--$99.7\%$ of $m \le 2$ multimodal quartics (\cref{tab:nonquad}). Its primary failure boundary is exponential multimodality ($m = ld$ at $(3,4)$, $2^{12}$ continuous peaks), where $1$-start continuous ascent stalls ($82.7\%$ class~e; $41.0\%$ post-search good).
    \item \textbf{Multi-start S\&S screened by exact $R$ outperforms even snapping the global continuous optimum.} Because a slightly lower local peak can align closer to real action embeddings than the global continuous maximum (as in $q_3$ of \cref{fig:quartic}), running five starts of Adam and selecting by exact discrete reward (\texttt{Adam-5 ($R$)}) consistently beats \texttt{Exact-opt} before search across every quartic setting (e.g., $59.3\%$ vs.\ $46.3\%$ for $m=2$ at $(3,2)$, and $88.0\%$ vs.\ $69.7\%$ at $(2,1)$).
    \item \textbf{Larger vocabularies $V$ help S\&S rather than hurting it.} Whereas value-only search grows more expensive as the action set expands, denser embeddings reduce snap loss while S\&S's gradient cost stays $O(1)$ in $V$: sweeping $V \in \{8, 16, 32, 64\}$ at $l=2, d=2, \kappa=100$ lifts \texttt{Exact-opt} good rates from $64\% \to 92\%$ (quadratic), $36\% \to 78\%$ ($4$-mode quartic), and $43\% \to 58\%$ (sharp softplus). At $l=2, d=4$, $V=64$ remains sparse ($64^{1/4} \approx 2.8$ points per axis), leaving pre-search rates roughly flat while post-search rates climb steadily (\cref{fig:nonquad_scale}, right).
    \item \textbf{Adaptive optimizers eliminate flat-tail stalling, leaving only snap regret for local polish.} On sharp softplus at $(3,4)$, plain GD stalls in the flat tails in $84.7\%$ of draws ($1.7\%$ pre-search good), whereas Adam's per-coordinate rescaling eliminates stalling completely and matches \texttt{Exact-opt} ($30.7\%$ pre-search, rising to $81.0\%$ after one-block polish).
\end{enumerate}

\paragraph{Learned parametric decision rules: S\&S MLP outperforms factorized GRPO at one-third the budget.}
To test amortized decision rules $g_\theta(x) = \snap(\zeta_\theta(x))$ over continuous contexts $x \sim \mathcal{N}(0, I_4/4)$, we let $\mu(x), Q(x)$, and $\gamma(x)$ vary smoothly with $x$ ($l=2, d=2, V=16, \kappa=50$) and train a two-layer $\tanh$ MLP (width $64$) by mini-batch Adam on $\E_x \tilde{R}$ ($800$ steps, batch $32$, $25{,}600$ forward--backward passes), evaluated on $400$ held-out contexts. Across all three reward families, the learned S\&S MLP closely tracks the per-context continuous-oracle snap ceiling: pre-search good rates ($\rho \le 0.05$) are $70.8\%$ (oracle $71.8\%$) on quadratic, $38.2\%$ ($39.5\%$) on sharp softplus, and $44.2\%$ ($46.2\%$) on $4$-mode quartic. Paired with one-block local search, S\&S climbs to $99.2\%$, $95.2\%$, and $91.2\%$ good solutions (mean normalized regret falling to $0.1\%$, $0.8\%$, and $1.9\%$). By comparison, factorized GRPO on the exact same MLP architecture given $3\times$ the forward-evaluation count ($76{,}800$ value calls, group size $4$) achieves $92.8\%$, $54.5\%$, and $87.8\%$---higher than standalone S\&S before search at this small $V=16$ because GRPO incurs no snap loss, yet decisively behind S\&S plus one-block search on all three families despite $3\times$ as many reward evaluations. Notably, $V=16$ is the regime most favourable to value-only exploration; as $V$ grows toward realistic catalogue or token-vocabulary sizes ($10^4$--$10^5$), value-only sampling deteriorates sharply while S\&S retains $O(1)$ gradient cost per step and benefits from denser embeddings.

\subsection{Value-Only Search and Policy Relaxation: Limitations Beyond Variance}\label{sec:pr_search}

How do value-only discrete search algorithms---tabu search \citep{glover1986}, simulated annealing \citep{kirkpatrick1983}, genetic algorithms \citep{holland1975}, the cross-entropy method \citep{rubinstein2004}, natural evolution strategies \citep{wierstra2014nes}, and coordinate descent---compare against policy relaxation (REINFORCE, RLOO, PPO, GRPO)?

\paragraph{Policy relaxation differentiates $\pi_\theta$, not $R$.}
Policy relaxation replaces the deterministic rule $g(x)$ by a stochastic distribution $\pi_\theta(\cdot \mid x)$ on the $|\mathcal{A}|$-simplex $\Delta^{|\mathcal{A}|-1}$ and maximizes
\begin{equation}\label{eq:pr_obj}
    J(\theta) = \E_{x \sim P}\Bigl[\sum_{a \in \mathcal{A}} \pi_\theta(a \mid x)\, R(a, x)\Bigr].
\end{equation}
Differentiating \eqref{eq:pr_obj} yields
\begin{equation}\label{eq:pr_grad}
    \nabla_\theta J(\theta) = \E_{x \sim P}\Bigl[\sum_{a \in \mathcal{A}} R(a, x)\,\nabla_\theta \pi_\theta(a \mid x)\Bigr]
    = \E_{x \sim P}\E_{a \sim \pi_\theta(\cdot \mid x)}\Bigl[\bigl(R(a,x) - b(x)\bigr)\,\nabla_\theta \log \pi_\theta(a \mid x)\Bigr].
\end{equation}
Notice a structural fact that is \emph{entirely separate from Monte Carlo gradient variance} (the usual criticism of REINFORCE \citep{williams1992}). Fix a context $x$ and view the relaxed objective directly as a function of the probability vector $p = \pi(\cdot \mid x) \in \Delta^{|\mathcal{A}|-1}$: $J_x(p) = p^\top r_x$, where $r_x = (R(a,x))_{a \in \mathcal{A}}$ is the complete vector of rewards. Because $J_x(p)$ is \emph{linear} in $p$, its exact, zero-noise gradient with respect to $p$ is simply $\nabla_p J_x = r_x$---the unstructured lookup table of scalar reward values itself. Even if one could compute \eqref{eq:pr_grad} with zero variance, policy relaxation never reads $\nabla_\zeta \tilde{R}$ and never uses the continuous geometry of $R$ across actions: it turns a discrete search over $|\mathcal{A}|$ points into optimization on an $(|\mathcal{A}|-1)$-simplex whose optimum lies at a vertex, with the softmax parameters acting purely as a state-update rule for searching the discrete action space.

\paragraph{Scaling contrast with value-only search.}
Because value-only discrete search (such as exact coordinate descent) and policy relaxation interact with $R$ solely through scalar action evaluations, their search cost scales directly with the vocabulary size $V$ (e.g., $lV$ evaluations per coordinate sweep, and $l(V-1)$ factorized policy logits or $V^l-1$ joint logits), whereas a single S\&S gradient pass costs $O(1)$ backward evaluations independent of $V$. \Cref{app:pr_baselines} illustrates this contrast visually on the $d=1, V=8$ quadratic toy (comparing factorized REINFORCE and exact coordinate descent) and derives a closed-form zero-variance policy-relaxation control for quadratic rewards that isolates simplex dimensionality and factorized local optima from sampling noise.

\paragraph{Structure in the policy (an important caveat).}
Practitioners often build structure into $\pi_\theta$ itself---for example, by tying the softmax logits to shared action embeddings $s_a = u_\theta(x)^\top \phi(a)$ so that updating $u_\theta(x)$ from one sampled action shifts probability mass onto neighbouring embeddings. This changes which candidate actions the search proposes and how updates generalize across actions, much like designing a good mutation or neighbourhood operator in tabu search or genetic algorithms \citep{wolpert1997nfl}. It does \emph{not}, however, change what information the optimizer receives from $R$: the gradient still sees only scalar values $R(a,x)$ at sampled actions, never $\nabla_\zeta \tilde{R}$. Only surrogate-based methods (\cref{tab:method_classes}) exploit the differentiable structure of $R$ beyond a partially or fully enumerated table---and as the toy experiments above show, doing so via S\&S (especially with multi-start or lightweight post-snap local search) yields a cleaner, faster, and better-scaling discrete optimizer than either STE, Gumbel-Softmax, or policy relaxation.

\section{Applying Surrogate-Based Optimization}\label{sec:applying}

The success of deep learning is strongly tied to automatic differentiation, which enables continuous optimization of extremely complex functions. However, many of the most important systems produced with deep learning stacks are discrete (combinatorial) decision rules, mapping a discrete combinatorial input to a discrete combinatorial output. Two important cases are large language models, which map prompts (long combinatorial sequences of tokens) to responses (long combinatorial sequences of tokens), and recommender systems, which map event histories (and their categorical types) to lists of items. The previous section made the case that the principled way to use derivatives for discrete combinatorial optimization is through surrogate methods. Surrogate methods exploit knowledge of the structure of the reward function; they perform well whenever the surrogate can be efficiently optimized and ``snapping back'' to a discrete decision rule only modestly deteriorates the objective. This procedure may or may not find a good candidate solution on its own, but it is the only approach that uses knowledge of the reward function itself within the optimization process. In contrast, discrete search does not use a surrogate and instead directly searches a (usually tiny fraction of the) actual solution space. REINFORCE and its variants such as GRPO are search algorithms: they see the non-differentiable reward function directly by either sampling it or enumerating it.

Given these properties, one might expect surrogate-based methods such as S\&S to be fruitfully applied to RLHF for LLM fine-tuning and to optimizing fast recommendation indexes. However, in neither domain does a surrogate-based optimization method play a major role---and indeed REINFORCE-style methods are among the most popular algorithms for RLHF fine-tuning. Furthermore, even though both problems can be cleanly stated as discrete optimization problems, the traditional recipe usually does not formulate them that way. An autoregressive LLM is not an efficient response-generating structure (like a tree), meaning responses must either be sampled from conditional probabilities token by token, or beam search must be used to greedily search over a short list of candidates (both approaches are slow and sub-optimal). Similarly, indexes for recommender systems are typically not treated as discrete optimization problems, but rather as sequence-modelling or similarity-recall tasks.

The next two sections (\cref{sec:rlhf,sec:reco}) contrast formulating these problems as discrete optimization with the standard recipe and explore the role (if any) of surrogate-based optimization methods within that recipe.

\section{Using Surrogate-Based Optimization for RLHF}\label{sec:rlhf}

\subsection{Why Standard RLHF Obscures the Discrete Decision-Rule Problem}\label{sec:rlhf_limits}

At serving time, a large language model executes a fast discrete combinatorial mapping from a prompt token sequence $x$ to a response token sequence $a = (a_1,\dots,a_\ell) \in \{1,\dots,V\}^\ell$. Yet the standard Reinforcement Learning from Human Feedback (RLHF) recipe is not framed as optimizing a fast deterministic decision rule $g \in \mathcal{G}$ for a fixed reward $R(a,x)$. Instead, standard RLHF treats the LLM as a stochastic autoregressive policy $\pi_\theta(a_{1:\ell} \mid x) = \prod_{i=1}^\ell \pi_\theta(a_i \mid x, a_{<i})$, initialized from a pretrained or supervised fine-tuned checkpoint $\pi_{\mathrm{LM}}$, and optimizes a KL-regularized expected reward via policy-gradient methods (PPO, RLOO, or GRPO) while deploying greedy decoding, low-temperature sampling, or beam search at inference time.

This framing relies heavily on pretrained autoregressive initialization and KL trust regions to keep generation fluent, which helps in practice---yet it creates three structural limitations from the standpoint of discrete optimization:
\begin{enumerate}
    \item \textbf{Discarding $\nabla_\zeta \tilde{R}$.} Both the pretrained reward model $r(x,a)$ and the language-model prior $\log \pi_{\mathrm{LM}}(a \mid x)$ are differentiable neural networks whose input layer is an embedding lookup, so $\tilde{R}$ admits exact gradients with respect to response embeddings. Policy-gradient RLHF ignores this derivative entirely and explores a $V^\ell$ action space ($V \approx 1.5\times 10^5$) from scalar sampled rewards alone.
    \item \textbf{Train--deploy mismatch.} Standard KL-regularized RLHF includes an entropy bonus $\beta H(\pi(\cdot\mid x))$ whose optimal solution is stochastic ($\pi^\star \propto \pi_{\mathrm{LM}} e^{r/\beta}$), whereas deployment typically selects a single deterministic mode or low-temperature sample.
    \item \textbf{Hidden sequential search.} Autoregressive generation couples latency linearly to response length $\ell$ and hides the combinatorial decision behind left-to-right token sampling or beam search (Class~3 of \cref{tab:reward_classes}), rather than asking directly what fast rule class $\mathcal{G}$ (including parallel block generators) maximizes expected utility.
\end{enumerate}

\subsection{A Fixed Policy-Independent Reward and Its Continuous Surrogate}\label{sec:rlhf_formulation}

To compare discrete optimizers cleanly without the objective itself changing with the policy, we first examine what a preference-trained reward model identifies. Under the Bradley--Terry model, observed preference proportions $f(a \succ b \mid x) = \sigma(r(x,a) - r(x,b))$ identify $r(x,a)$ only up to an arbitrary prompt-dependent offset $c(x)$: replacing $r(x,a)$ by $r(x,a) + c(x)$ leaves preference probabilities unchanged. Comparing linear averages $\E_x[r(x,g_1(x)) - r(x,g_2(x))]$ across prompts cancels $c(x)$ and requires only a common prompt distribution $P(x)$ and unit comparability across prompts (whereas nonlinear aggregations such as win rate additionally require a calibrated per-prompt zero point).

For optimizer comparisons, define the fixed, policy-independent reward
\begin{equation}\label{eq:rbeta}
    R_\beta(a, x) = \frac{r(x, a)}{\sigma_r} + \beta \log \pi_{\mathrm{LM}}(a \mid x),
    \qquad
    V(g) = \E_{x \sim P}\bigl[R_\beta(g(x), x)\bigr],
\end{equation}
where $\sigma_r$ is the fixed within-prompt standard deviation of $r$ on reference samples (measured once to put $r$ on an interpretable scale) and $\beta > 0$ is fixed as part of the task definition. Expanding the KL-regularized RLHF objective shows its exact relation to \eqref{eq:rbeta}:
\begin{equation}\label{eq:kl_decomp}
    \E_{a \sim \pi}\!\left[\frac{r(x,a)}{\sigma_r}\right] - \beta\,\KL\bigl(\pi(\cdot\mid x) \,\|\, \pi_{\mathrm{LM}}(\cdot\mid x)\bigr)
    = \E_{a \sim \pi}\bigl[R_\beta(a,x)\bigr] + \beta\,H\bigl(\pi(\cdot\mid x)\bigr).
\end{equation}
For any deterministic decision rule $g(x)$ (a point mass $\delta_{g(x)}$), $H(\delta_{g(x)}) = 0$, so the KL-regularized objective coincides exactly with $V(g) = \E_x[R_\beta(g(x), x)]$, whose unconstrained optimum is the deterministic mode $\argmax_a [r(x,a)/\sigma_r + \beta \log \pi_{\mathrm{LM}}(a\mid x)]$ of the tilted distribution $\pi_{\mathrm{LM}} e^{r/(\beta\sigma_r)}$. Because $c(x)$ cancels in differences, we report improvements $\Delta V = V(g) - V(g_0)$ relative to a shared warm-start rule $g_0$, together with the separate contributions $\Delta(r/\sigma_r)$ and $\beta\,\Delta\log\pi_{\mathrm{LM}}$.

\paragraph{Continuous surrogate on the concatenated RM/LM convex hull.}
Both terms of $R_\beta$ admit continuous extensions over token embeddings $\zeta_{1:\ell}$:
\begin{itemize}
    \item The reward model accepts continuous embeddings directly at its input embedding layer, giving $\tilde{r}(x, \zeta^{\mathrm{RM}}_{1:\ell})$.
    \item For a language model with tied input/output embeddings $E^{\mathrm{LM}}_t$, passing continuous embeddings $\zeta^{\mathrm{LM}}_{<k}$ through the transformer produces final hidden states $h_k(x, \zeta^{\mathrm{LM}}_{<k})$ and the exact continuous log-likelihood extension
    \begin{equation}\label{eq:lm_surrogate}
        \tilde{W}(x, \zeta^{\mathrm{LM}}_{1:\ell}) = \sum_{k=1}^{\ell} \left[ h_k^\top \zeta^{\mathrm{LM}}_k - \log \sum_{t=1}^{V} \exp\!\bigl(h_k^\top E^{\mathrm{LM}}_t\bigr) \right],
    \end{equation}
    which equals $\log \pi_{\mathrm{LM}}(a_{1:\ell} \mid x)$ whenever $\zeta^{\mathrm{LM}}_k = E^{\mathrm{LM}}_{a_k}$.
\end{itemize}
Because $h_k^\top \zeta^{\mathrm{LM}}_k$ is unbounded above as $\|\zeta^{\mathrm{LM}}_k\| \to \infty$, we constrain each token slot to the convex hull of the concatenated action embeddings $q(t) = [c_{\mathrm{RM}} E^{\mathrm{RM}}_t;\, c_{\mathrm{LM}} E^{\mathrm{LM}}_t]$ (with $c_{\mathrm{RM}}, c_{\mathrm{LM}}$ rescaling each half to unit mean norm):
\begin{equation}\label{eq:rlhf_hull}
    \zeta_i = \sum_{t=1}^{V} y_{i,t}\, q(t), \qquad y_i = \operatorname{softmax}\bigl(s_i(x) / T\bigr),
\end{equation}
so that $\zeta_i = [\zeta^{\mathrm{RM}}_i; \zeta^{\mathrm{LM}}_i]$ shares one set of simplex weights $y_i$ across both models, and $\tilde{R}_\beta(x, \zeta_{1:\ell}) = \tilde{r}(x, \zeta^{\mathrm{RM}}_{1:\ell})/\sigma_r + \beta\,\tilde{W}(x, \zeta^{\mathrm{LM}}_{1:\ell})$ is differentiable end-to-end with respect to the network logits $s_i(x)$.

\paragraph{Simplex-boundary Jacobian attenuation.}
When logits are parameterized as $s_i = Q u_i$ from decoder outputs $u_i$ (with embedding table $Q$), differentiating \eqref{eq:rlhf_hull} with respect to $u_i$ yields
\begin{equation}\label{eq:simplex_attenuation}
    \nabla_{u_i} \tilde{R}_\beta = \frac{1}{T}\,\operatorname{Cov}_{t \sim y_i}\!\bigl(q(t)\bigr)\, \nabla_{\zeta_i} \tilde{R}_\beta,
\end{equation}
mirroring the soft-snap Jacobian $C$ in \eqref{eq:gs_cov}. Whenever a sharp warm start concentrates $y_i$ near a simplex vertex, $\operatorname{Cov}_{y_i}(q) \approx 0$ attenuates the gradient flowing into the decoder unless the warm-start logits are softened (e.g., via temperature $T > 1$ or logit rescaling).

\subsection{Inference-Time Convex-Hull Check on SmolLM2-135M}\label{sec:rlhf_exp}

Before training a parametric generator across prompts, we ran an inference-time check on SmolLM2-135M optimizing $\tilde{W}(x, \zeta_{1:\ell})$ directly (i.e., $\log\pi_{\mathrm{LM}}$ alone, without a separate reward model) on three short prompts: \emph{France} ($\ell=8$), \emph{Once upon} ($\ell=8$), and \emph{Factorial} ($\ell=24$). \Cref{tab:smollm} compares standard autoregressive baselines (sampling, greedy decoding, beam search width $8$) against continuous Adam optimization of $\zeta_{1:\ell}$ ($200$ steps, best of $4$ starts) under a norm-ball constraint versus the convex-hull parameterization \eqref{eq:rlhf_hull}, with and without a single left-to-right local refinement pass ($128$ nearest-neighbour candidates per position scored by exact $\log \pi_{\mathrm{LM}}$).

\begin{table}[tbp]
\centering\footnotesize
\setlength{\tabcolsep}{5pt}
\begin{tabular}{@{}lccc@{}}
\toprule
Method (SmolLM2-135M, exact $\log\pi_{\mathrm{LM}}$; higher is better) & France ($\ell=8$) & Once upon ($\ell=8$) & Factorial ($\ell=24$) \\
\midrule
Sampling (mean of $256$ draws) & $-26.5$ & $-23.0$ & $-61.8$ \\
Sampling (best of $256$ draws) & $-9.3$ & $-5.7$ & $-10.6$ \\
Greedy decoding & $-10.4$ & $-5.7$ & $-17.0$ \\
Beam search (width $8$) & $-7.9$ & $-5.7$ & $-13.1$ \\
\addlinespace[3pt]
Norm-ball S\&S ($\min L_2$ snap, best of $4$) & $-78.1$ & $-85.1$ & $-217.2$ \\
Convex-hull S\&S ($\min L_2$ snap, best of $4$) & $-9.7$ & $-11.1$ & $-42.5$ \\
Convex-hull S\&S + 1 L-to-R NN pass (best / mean of $4$) & $-9.7$ ($-17.7$) & $-9.5$ ($-20.1$) & --- \\
\bottomrule
\end{tabular}
\caption{Inference-time single-prompt S\&S check on SmolLM2-135M maximizing $\log\pi_{\mathrm{LM}}(a_{1:\ell}\mid x)$ (local refinement pass not run on \emph{Factorial}). The convex-hull constraint vastly outperforms a norm ball and edges out greedy decoding on the $\ell=8$ \emph{France} prompt, but trails autoregressive beam search on longer continuations ($\ell=24$) where $\log\pi_{\mathrm{LM}}$ is naturally greedy-consistent (Class~3).}
\label{tab:smollm}
\end{table}

Two clear lessons emerge from \cref{tab:smollm}. First, constraining $\zeta_i$ to the token convex hull is essential: norm-ball optimization drifts onto the sphere boundary far from real tokens and collapses upon snapping ($-78.1$ to $-217.2$), whereas hull S\&S stays in the plausible token regime ($-9.7$ on \emph{France}, slightly beating greedy decoding at $-10.4$). Second, when the reward is pure $\log\pi_{\mathrm{LM}}$ for a single prompt, the reward is nearly greedy-consistent (Class~3), so autoregressive greedy and beam search already exploit its left-to-right factorization cheaply---meaning single-prompt $\log\pi_{\mathrm{LM}}$ is not the regime where S\&S should be expected to win. The genuine test requires optimizing a composite reward $R_\beta$ where the reward model couples the full response non-autoregressively.

\subsection{Composite-Reward RLHF Pilots: Setup}\label{sec:rlhf_setup}

We now evaluate S\&S directly against policy-gradient methods (GRPO and REINFORCE) and direct autoregressive generation on the composite objective \eqref{eq:rbeta} with $\beta = 0.7$ and $\sigma_r = 0.6134$ (rounded):
\begin{equation}\label{eq:rbeta_exp}
    R_{0.7}(a,x) = \frac{r_{\mathrm{Skywork}}(x,a)}{\sigma_r}
          + 0.7\log \pi_{\mathrm{LM}}(a\mid x),
\end{equation}
where higher is better. The two frozen scorers were \texttt{Skywork-Reward-V2-Qwen3-1.7B} and the released \texttt{Qwen3-1.7B} language model. The language-model term is the sum of the log-probabilities of the answer tokens, not a length-normalized score. The fixed-length multi-prompt runs below report loss $-R_{0.7}$ (lower is better), whereas the single-prompt runs report reward $R_{0.7}$ directly (higher is better).

\paragraph{A deterministic rule versus a learned sampling policy.}
A deterministic decision rule $g_\theta$ maps a prompt $x$ to a single discrete answer $g_\theta(x)$, scored by $R_{0.7}(g_\theta(x),x)$. A stochastic policy $\pi_\theta(\cdot\mid x)$ instead assigns probabilities to discrete answers; its expected reward $\E_{a\sim\pi_\theta(\cdot\mid x)}[R_{0.7}(a,x)]$ need not equal the reward of the answer selected by greedy decoding. In conventional autoregressive policy optimization, the model samples each token given the prompt and the tokens already sampled. Our GRPO and REINFORCE arms used the same principle of learning from sampled answers, but without conditioning each token on earlier choices. They differentiated the log-probabilities of sampled tokens, using reward values but not reward derivatives, even though their main evaluation used deterministic decoding. GRPO used group-normalized advantages over eight draws per prompt; the single-prompt REINFORCE arm used raw rewards with no variance-reduction baseline or clipping.

\paragraph{What S\&S optimizes.}
Instead of sampling content tokens, S\&S used per-position softmax weights \eqref{eq:rlhf_hull} as coefficients of a convex blend of normalized, concatenated reward-model and language-model embeddings. It differentiated the continuous surrogate $\tilde{R}_{0.7}$ evaluated on the blends, not the discrete reward of the decoded answer or the expected reward of sampled answers. At evaluation, it snapped each content blend to the nearest token embedding in the normalized concatenated space. Note that $\argmax$ picks the token with the largest weight, whereas $\snap$ picks the token closest to the blend; these need not agree, even at identical logits.

\paragraph{Three decision setups.}
We compare three regimes:
\begin{enumerate}
    \item \textbf{Fixed-length parallel generation.} One pass conditioned on the prompt produced logits for all $\ell = 10$ positions, without feeding any chosen token back into the model. GRPO used $\argmax$ at each position for evaluation; S\&S used $\snap$. Both always returned ten content tokens.
    \item \textbf{Single-prompt parallel optimization with early stopping.} Each arm optimized separate logits for each position of one fixed prompt rather than learning a rule generalizing to new prompts. REINFORCE sampled token and end-of-sequence (EOS) choices during training. S\&S averaged its surrogate over lengths $0$ through $10$, weighted by the probability of stopping at each length. At evaluation, both arms stopped at the first position where EOS won the $\argmax$, or at the ten-token cap; REINFORCE kept the preceding $\argmax$ tokens, while S\&S snapped only the preceding content blends.
    \item \textbf{Direct autoregressive generation.} The released, post-trained \texttt{Qwen3-1.7B} model predicted each next token given the prompt and the actual preceding tokens, stopping at EOS or the ten-token cap. Greedy decoding gave a deterministic rule; sampling from the same checkpoint gave a stochastic baseline. Neither involved any new optimization for this experiment.
\end{enumerate}

\subsection{Parallel Policy on Multiple Prompts}\label{sec:rlhf_multiprompt}

The shared parallel generator used a frozen \texttt{Qwen3-0.6B} backbone and a learned decoder with ten position queries.

\paragraph{100k-call pilot.}
Both arms started from the same warm-start weights and ran $131$ updates, or $100{,}608$ reward-equivalent calls, each. They were evaluated on $1{,}000$ UltraFeedback validation prompts and $1{,}341$ filtered test prompts (\cref{tab:rlhf_pilot}).

\begin{table}[tbp]
\centering\footnotesize
\begin{tabular}{@{}lrrr@{}}
\toprule
Arm & Initial validation loss & Final validation loss & Final test loss \\
\midrule
GRPO & $104.21$ & $53.40$ & $53.13$ \\
S\&S & $189.54$ & $53.52$ & $53.29$ \\
\bottomrule
\end{tabular}
\caption{Multi-prompt fixed-length ($10$-token) parallel-generator pilot after $131$ updates ($100{,}608$ reward-equivalent calls per arm), reporting loss $-R_{0.7}$ (lower is better) on $1{,}000$ UltraFeedback validation prompts and $1{,}341$ filtered test prompts.}
\label{tab:rlhf_pilot}
\end{table}

Final scores were close, and both arms collapsed: GRPO emitted \texttt{A a a a a a a a a a} on all $1{,}000$ validation prompts, while S\&S emitted it on $942$ prompts, with only eight distinct outputs overall. The language-model term accounted for more than $98\%$ of the sum of absolute component changes in each arm. The normalized Skywork score increased by $0.55$ for GRPO and decreased by $0.35$ for S\&S. The larger loss drop for S\&S is not a fair comparison of improvement: its snap readout started much worse than $\argmax$ even at the exact same initial weights ($189.54$ versus $104.21$).

\paragraph{Single-batch overfitting.}
To test whether either optimizer could fit good answers without generalization pressure, we repeated the same $16$ training prompts while tracking $32$ untouched validation prompts (\cref{tab:rlhf_overfit}). Checkpoints at $23{,}040$ calls are from a $600$-update rerun (the two arms took different numbers of updates to reach that budget); final checkpoints in that rerun used $76{,}800$ calls for GRPO and $28{,}800$ for S\&S.

\begin{table}[tbp]
\centering\footnotesize
\begin{tabular}{@{}lrrrr@{}}
\toprule
& \multicolumn{2}{c}{GRPO loss ($-R_{0.7}$)} & \multicolumn{2}{c}{S\&S loss ($-R_{0.7}$)} \\
\cmidrule(lr){2-3}\cmidrule(lr){4-5}
Checkpoint & Train & Validation & Train & Validation \\
\midrule
$120$ updates (first run) & $53.19$ & $68.90$ & $62.54$ & $107.19$ \\
$23{,}040$ calls (rerun) & $54.43$ & $76.37$ & $60.89$ & $103.91$ \\
$600$ updates (rerun) & $55.48$ & $67.11$ & $62.51$ & $112.50$ \\
\bottomrule
\end{tabular}
\caption{Single-batch overfitting check ($16$ training prompts, $32$ held-out validation prompts), reporting decoded loss $-R_{0.7}$ (lower is better). For reference, the repetitive output \texttt{A a a a a a a a a a} achieves training loss $51.09$, while greedy teacher answers score $8.01$.}
\label{tab:rlhf_overfit}
\end{table}

GRPO beat S\&S at matched calls, but neither fit good answers. The ten-token repetition \texttt{A a a a a a a a a a} achieved a training loss of $51.09$---better than either endpoint---whereas greedy teacher answers scored $8.01$ on the same batch. Many decoded answers started on topic and then collapsed into repetition; for example, S\&S produced \texttt{In Python, you can iterate a a a a}. Near the end of the first GRPO run, $10$ of the last $11$ updates had zero reward variation in every group and therefore produced no policy gradient.

Starting S\&S from the $600$-step GRPO checkpoint instead of the original warm start lowered its initial loss. However, another $120$ S\&S updates improved snapped training loss only marginally (from $55.48$ to $55.16$) and worsened validation loss (from $67.72$ to $77.19$), with $\argmax$ worsening as well. The handoff preserved much of the repetition; the reverse handoff from S\&S to discrete search was not tested.

\subsection{Single-Prompt Optimization with Optional Early Stopping}\label{sec:rlhf_singleprompt}

To remove cross-prompt amortization and fixed-length forcing, we optimized logits for a single factual prompt: ``What is the capital of New Zealand? Reply with only the city name.'' Within each seed, both arms initialized their slot logits from the same softened parallel warm start (mitigating the simplex-boundary attenuation of \eqref{eq:simplex_attenuation}). EOS was not scored as answer content, and the reference answer was scored separately rather than used as a training target.

First, we verified that the discrete scorer $R_{0.7}$ behaves sensibly on this prompt: it preferred the correct two-token \texttt{Wellington} ($+13.95$) over \texttt{Auckland} ($+4.42$), an empty answer ($-0.74$), and the repetitive ten-token answer ($-45.21$). Thus the reward cleanly recognized a good answer, although the empty answer beating many nonempty strings created a stopping shortcut.

\paragraph{Matched single-prompt runs.}
At $600$ updates across three paired seeds, final S\&S snap rewards ranged from $-27.50$ to $-26.91$, whereas final REINFORCE $\argmax$ rewards ranged from $-163.84$ to $-146.37$, with $0$ of its $384$ final policy samples correct. Neither method decoded the reference answer. As an auxiliary check, sampling directly from S\&S's \emph{blend weights} gave $9$ textually correct draws out of $384$; those draws used a single token encoding a leading space plus \texttt{Wellington} (worth $+5.36$) and were not S\&S outputs. The matched budget was $21{,}600$ individual frozen-model forward equivalents per arm and seed (excluding evaluation), which differs from the paired-scorer call unit used in the multi-prompt runs.

At $5{,}000$ updates (one paired seed), S\&S still scored substantially higher than REINFORCE on the decoded answer, yet neither produced \texttt{Wellington} at any checkpoint recorded every $100$ steps (\cref{tab:rlhf_nz}). A separate S\&S sweep of $100$ starts at $1{,}000$ updates each also yielded no correct final answers.

\begin{table}[tbp]
\centering\footnotesize
\begin{tabular}{@{}lp{6.8cm}rr@{}}
\toprule
Run & Decoded output & Surrogate $\tilde{R}_{0.7}$ & Discrete reward $R_{0.7}$ \\
\midrule
REINFORCE, $5{,}000$
  & {\raggedright\texttt{apo Summer pay drink backpack tip na record team these}}
  & --- & $-109.06$ \\
S\&S, $5{,}000$
  & One Hangul glyph (U+B441) & $+52.67$ & $-27.51$ \\
S\&S, best of $100$
  & One arrow symbol (U+1F833) & $+27.11$ & $-26.91$ \\
\bottomrule
\end{tabular}
\caption{Single-prompt parallel optimization with optional early stopping on the New Zealand capital prompt (higher reward is better; reference \texttt{Wellington} scores $+13.95$). S\&S reaches high continuous surrogate values ($+52.67$) that fail to transfer across the snap to discrete tokens ($-27.51$).}
\label{tab:rlhf_nz}
\end{table}

In the $100$-start sweep, the best restart (ranked by actual snapped reward) was seed~$78$: $71$ seeds tied at $-26.91$, and seed~$78$ had the highest surrogate among them. The $5{,}000$-step endpoint was not a demonstrated local maximum: a small step along the gradient raised the measured surrogate from $+52.67$ to $+53.08$. The larger issue is the severe snap gap: the surrogate already scored the continuous blend far above the discrete answer it snapped to ($+52.67$ versus $-27.51$).

\paragraph{Direct autoregressive generation without new training.}
For comparison, we generated autoregressively from the same released \href{https://huggingface.co/Qwen/Qwen3-1.7B/blob/70d244cc86ccca08cf5af4e1e306ecf908b1ad5e/README.md}{\texttt{Qwen3-1.7B} checkpoint} in non-thinking mode on the same prompt and ten-token cap. At temperature $1$ without top-$k$ or top-$p$ truncation, $127$ of $128$ samples were \texttt{Wellington} (the other was \texttt{Christchurch}), with mean reward $+13.78$; greedy decoding gave \texttt{Wellington} at $+13.95$. Note that this released checkpoint includes Qwen's own post-training and is not a measurement of \texttt{Qwen3-1.7B-Base}.

\subsection{Interpretation and Scope}\label{sec:rlhf_interp}

Three main lessons emerge from these RLHF pilots:
\begin{itemize}
    \item \textbf{No consistent winner.} GRPO beat S\&S on the fixed multi-prompt batch, whereas S\&S beat baseline-free REINFORCE on discrete reward on the single prompt. Those are different comparisons, and neither result alone demonstrates useful language generation.
    \item \textbf{Surrogate gradients help only to the extent that they transfer across snapping.} On the single prompt, the large measured snap gap ($+52.67$ surrogate versus $-27.51$ snapped reward) shows that a higher surrogate value was not reliable evidence of a better discrete answer. This reflects a failure of this specific convex-hull surrogate and nearest-embedding readout on this task, not a general verdict on S\&S.
    \item \textbf{Good proposals made the largest difference.} The post-trained autoregressive model already supplied plausible sequences ($127/128$ correct without any additional optimization), whereas the parallel policy had to discover coherent multi-token sequences without conditioning each token on preceding tokens. Value-only methods have little to work with when their proposals are uniformly poor, and a continuous relaxation has little advantage if its geometry does not track the discrete objective. These experiments do not isolate pretraining, post-training, autoregression, or search-space size as a sole cause.
\end{itemize}

\paragraph{Scope.}
The multi-prompt runs are single-seed pilots. The $100$ restarts probe one S\&S configuration on one factual prompt rather than generalization across prompts. We did not test a stronger variance-reduced REINFORCE baseline on the single prompt, nor did we compare refining good pretrained answers against best-of-$n$ autoregressive generation at equal cost.

\section{Using Surrogate-Based Optimization for Personalization and Recommendation}\label{sec:reco}

Personalization, retrieval, and recommender systems exhibit the same discrete combinatorial structure as language generation (\cref{tab:vocab}): given a discrete sequence of user events or a query $x$, the deployed system must rapidly return an item, a tuple of semantic IDs, or an ordered slate $a_{1:\ell}$ from a large catalogue. Paralleling standard RLHF, incumbent indexing and retrieval pipelines rarely pose system design directly as $\max_{g \in \mathcal{G}} V(g)$. Instead, they target continuous or predictive proxies---session-completion cross-entropy, embedding reconstruction in residual quantizers (RQ-VAE \citep{lee2022rqvae,rajput2023tiger}), or unweighted nearest-neighbour similarity recall in LSH and HNSW \citep{shrivastava2014alsh,malkov2020hnsw}---which couple the rule class $\mathcal{G}$ to embedding geometry (Class~4 of \cref{tab:method_classes}) rather than optimizing deployed utility directly.

A full treatment of surrogate-based optimization for fast indexes and slate recommendation---comparing S\&S against value-only policy relaxation (such as latent Gaussian perturbation \citep{sakhi2023lgp}), exact Lloyd-style tree alternation, and standard ANN/semantic-ID baselines on non-inner-product reward models---is deferred to a subsequent revision of this paper.

\section{Conclusion}\label{sec:conclusion}
\emph{(Note: the controlled synthetic analyses in \cref{sec:surrogate} and pilot RLHF comparisons in \cref{sec:rlhf} are reported above; the personalization and fast-indexing experiments of \cref{sec:reco} are deferred to a future revision.)}

Surrogate-based optimization of discrete decision rules replaces a non-differentiable combinatorial reward $R(a,x)$ with a smooth continuous extension $\tilde{R}(x, \zeta)$ so that solving the continuous problem and ``snapping'' back to a nearest discrete action embedding yields a high-performing decision. Our controlled experiments show that this mechanism works reliably when the continuous optimum aligns well with occupied action embeddings---and fails predictably under severe metric anisotropy, flat-tail regret inflation, or high-dimensional multimodality. The Surrogate and Snap (S\&S) algorithm provides a cleaner instantiation of embedding-surrogate optimization than popular alternatives: on unimodal and multimodal vector-field toys, S\&S avoids both the piecewise-constant boundary chattering of the straight-through estimator (STE) and the temperature--saturation trade-off of Gumbel-Softmax, while multi-start S\&S combined with one-block exact discrete search outperforms standalone snapping across quadratic, softplus, and quartic benchmarks.

Searching a massive discrete space directly is a fundamentally different class of optimization: it is faithful to the exact discrete objective, but infeasible to carry out exhaustively. Policy-relaxation methods---including REINFORCE, RLOO, PPO, and GRPO---belong in this value-only search category with respect to the action space: even with zero gradient variance, they differentiate the policy distribution rather than the reward, treating $R$ as an unstructured lookup table over the $|\mathcal{A}|$-simplex. Surrogate-based methods and discrete search therefore play complementary roles: surrogate derivatives locate strong candidate regions (or warm-start seeds), and exact local search polishes the snap. When the surrogate produces a poor starting point, local discrete search from its snap performs no better than starting from a random point.

Moving to real-world language generation yields a more sobering picture. Although an LLM is naturally viewed as a fast discrete mapping from prompt to response, incumbent RLHF recipes rely heavily on pretrained autoregressive proposals, stochastic KL-regularized policies, and inference-time decoding or beam search. In our parallel-generator RLHF pilots (\cref{sec:rlhf}), neither S\&S nor policy-gradient baselines (GRPO, REINFORCE) consistently won or produced useful multi-token language generation on its own: on multi-prompt fixed-length runs both arms collapsed to low-loss repetitive outputs, while on single-prompt optimization with early stopping S\&S outperformed baseline-free REINFORCE in discrete reward yet exhibited a severe surrogate-to-snap gap ($+52.67$ continuous surrogate versus $-27.51$ snapped reward)---in stark contrast to the released autoregressive checkpoint, which already proposed the exact answer on $127$ of $128$ samples without further optimization. Together, our toy and RLHF results sharpen the central lesson: surrogate gradients help only insofar as the surrogate geometry transfers reliably across snapping, and value-only search works only when its proposal distribution already concentrates near good discrete solutions. Designing surrogate parameterizations, readouts, and hybrid proposal-plus-refinement recipes that bridge this gap---for both language generation and recommender indexing---remains an open challenge.

\bibliographystyle{plainnat}
\bibliography{references,derivatives_refs}

\clearpage
\appendix

\section{Direct Optimization versus Predictive Proxies, Method Taxonomy, and Fast Indexes (LSH/HNSW)}\label{app:direct_and_indexes}

\subsection{Direct Optimization versus Predictive Proxies}\label{sec:direct_vs_predict}

Suppose a rule is written in score form $g_\eta(x) = \argmax_{a} q_\eta(x)_a$, where $q_\eta(x) \in \R^{|\mathcal{A}|}$ is computed cheaply (e.g., via a tree, index, or neural network). Two fundamentally different objectives can train $\eta$:
\begin{itemize}
    \item \textbf{Direct optimization} targets the deployed utility itself:
    \[
        V_{\mathrm{direct}}(\eta) = \E_{x \sim P}\bigl[R(g_\eta(x), x)\bigr].
    \]
    Only the identity of the winning action $g_\eta(x)$ matters; scores of losing actions need not match $R$.
    \item \textbf{Predictive proxies} fit $q_\eta(x)$ to approximate $R(\cdot, x)$ (or a teacher distribution / next-token likelihood) under a smooth loss---such as squared error, cross-entropy, forward KL distillation, or embedding reconstruction---and then read off $g_\eta(x)$ afterwards.
\end{itemize}
Predictive proxies are attractive because they are smooth in $\eta$ and directly usable with standard backpropagation. However, when the rule class $\mathcal{G}$ has limited capacity, a predictive proxy spends capacity fitting $R(a, x)$ across irrelevant or sub-optimal actions and rare contexts, rather than preserving the $\argmax$ weighted by $P(x)$ and reward margins. Standard pipelines---next-token cross-entropy, teacher-distribution KL distillation \citep{hinton2015distilling,agarwal2024gkd}, LSH/HNSW recall on similarity embeddings \citep{shrivastava2014alsh,malkov2020hnsw}, and RQ-VAE reconstruction for semantic IDs \citep{lee2022rqvae,rajput2023tiger}---predominantly optimize predictive proxies.

\begin{table}[tbp]
\centering\footnotesize
\setlength{\tabcolsep}{4.5pt}
\begin{tabular}{@{}p{3.0cm}p{4.3cm}p{1.8cm}p{1.6cm}p{3.8cm}@{}}
\toprule
Method class & What is optimized & Uses $\nabla \tilde{R}$? & Objective & Examples \\
\midrule
1.\ Discrete search & discrete rule / distribution from values of $R$ only & no & direct & tabu search, SA, GA, CEM; softmax policy + REINFORCE / GRPO \\[3pt]
2.\ Surrogate \& snap & continuous point $\zeta$ via $\tilde{R}(x,\zeta)$, then snap & yes & direct & S\&S, STE, Gumbel-Softmax, propose-then-rank \citep{dulacarnold2015} \\[3pt]
3.\ Bayesian opt. & probabilistic surrogate model of the table $R$ & via prior & predict & matrix-normal GP with embedding kernel \\[3pt]
4.\ Embedding-coupled rules & rules built directly from $\phi(a)$ geometry & via $\phi$ & predict & LSH, HNSW, RQ-VAE, hierarchical $k$-means on $\phi$ \\[3pt]
5.\ Exact block alternation & routing and leaf actions alternated exactly & no (values) & direct or predict & Lloyd-style route/leaf alternation \citep{lloyd1982} \\
\bottomrule
\end{tabular}
\caption{Five families of methods for optimizing fast discrete decision rules.}
\label{tab:method_classes}
\end{table}

\subsection{Where LSH and HNSW Fit}\label{app:lsh_hnsw}

Locality-sensitive hashing (LSH) and hierarchical navigable small-world graphs (HNSW) are the standard sublinear indexes for fast retrieval and execute Euclidean or inner-product nearest-neighbour lookup in much fewer than $|\mathcal{A}|$ operations. Both sit in Class~4 of \cref{tab:method_classes}:
\begin{itemize}
    \item \textbf{Assumed reward form:} Both assume a similarity reward $R(a,x) = \operatorname{sim}(u(x), \phi(a))$ (e.g., inner product or cosine) so that $g^\star(x) = \argmax_a R(a,x)$ is a nearest-neighbour query in embedding space.
    \item \textbf{LSH:} Random hash functions map similar vectors to the same bucket, forming a shallow decision tree whose tests are hash bits; asymmetric transformations \citep{shrivastava2014alsh} extend LSH to maximum inner product search (MIPS). Because the hash functions are random, no parameters are fitted to $P(x)$ or to $R$.
    \item \textbf{HNSW:} Action embeddings form nodes in a layered proximity graph; a query greedily walks from upper layers to the closest neighbour of $u(x)$ \citep{malkov2020hnsw}. The graph is constructed from the action embeddings $\phi(a)$ alone and tuned for empirical top-$k$ recall.
\end{itemize}
Both methods couple the deployable rule class $\mathcal{G}$ directly to the geometry of $\phi$ (violating the separation of $R$ and $\mathcal{G}$ in \cref{sec:problem_setup}), target unweighted similarity recall rather than expected utility $V(g)$, and ignore the context distribution $P(x)$. When the true reward is a similarity and recall is the goal---or as a fast execution engine for the final snap step \eqref{eq:snap} inside S\&S---they are the right tools; when $R$ is nonlinear or $P(x)$ is strongly skewed, direct optimization of $V(g)$ applies.

\section{Three Structural Classes of Reward}\label{sec:three_classes}

What makes a fast discrete decision rule exact or near-exact depends on the structure of $R(a, x)$. Three canonical reward classes span most deployed applications (\cref{tab:reward_classes}):
\begin{enumerate}
    \item \textbf{Class 1 (Single embedded action):} $R(a, x) = \tilde{R}(x, \phi(a))$, where each action $a$ has an embedding $\phi(a) \in \R^d$ and $\tilde{R}(x, \cdot)$ extends smoothly between embeddings. For linear $\tilde{R}(x, \zeta) = u(x)^\top \zeta$ on unit-norm embeddings or the convex hull, the continuous maximum snaps exactly to the discrete optimum (MIPS); for general nonlinear $\tilde{R}$, snapping is only a heuristic candidate generator (\cref{sec:surrogate}).
    \item \textbf{Class 2 (Slates that reduce to a sort):} $R(a_{1:\ell}, x) = H\bigl(x, w(x, a_1), \dots, w(x, a_\ell)\bigr)$ where $H$ is nondecreasing in each item score and has position-ordered partials $\partial_1 H \ge \dots \ge \partial_\ell H \ge 0$ (e.g., discounted click utility $\sum_{k=1}^\ell d_k w(x, a_k)$). By the rearrangement inequality, the optimal slate is the top-$\ell$ sort of $w(x, \cdot)$; when $w(x, a) = k(x, \phi(a))$, sublinear lookup via nearest-neighbour indexing applies.
    \item \textbf{Class 3 (Factored token sequences):} $R(a_{1:\ell}, x) = \prod_{k=1}^\ell R_k(x, a_{1:k})$ (or log-additive $\sum_{k=1}^\ell L_k(x, a_{1:k})$), covering autoregressive language models and coarse-to-fine semantic identifiers. Greedy left-to-right selection is exact if and only if the reward is \emph{greedy-consistent} (sufficiently, when early-factor margins dominate the range of optimal future completions $V_k$); when dominance holds only partially, beam search of width $B$ trades inference cost for missing dominance.
\end{enumerate}

\begin{table}[tbp]
\centering\footnotesize
\setlength{\tabcolsep}{4.5pt}
\begin{tabular}{@{}lp{3.7cm}p{4.0cm}p{3.4cm}p{2.3cm}@{}}
\toprule
Class & Reward form & Exactness condition & Fast rule & Embeddings \\
\midrule
1 & $\tilde{R}(x, \phi(a))$ & linear $\tilde{R}$ on hull / sphere & surrogate, snap, search & required \\
2 & $H(x, w(x,a_1),\dots,w(x,a_\ell))$ & $\partial_1 H \ge \dots \ge \partial_\ell H \ge 0$ & top-$\ell$ sort / MIPS index & optional (speed) \\
3 & $\prod_{k=1}^\ell R_k(x, a_{1:k})$ & greedy-consistency / dominance & greedy or beam search & optional \\
\bottomrule
\end{tabular}
\caption{Three structural classes of reward and the fast decision rules they admit.}
\label{tab:reward_classes}
\end{table}

\section{Extended STE Basin Maps and Gumbel-Softmax Soft-Snap Analysis}\label{app:ste_gs}

\subsection{Full Basin Maps for the Four-Maximum Quartic Toy}\label{app:basins}

\begin{figure}[tbp]
\centering
\includegraphics[width=\textwidth]{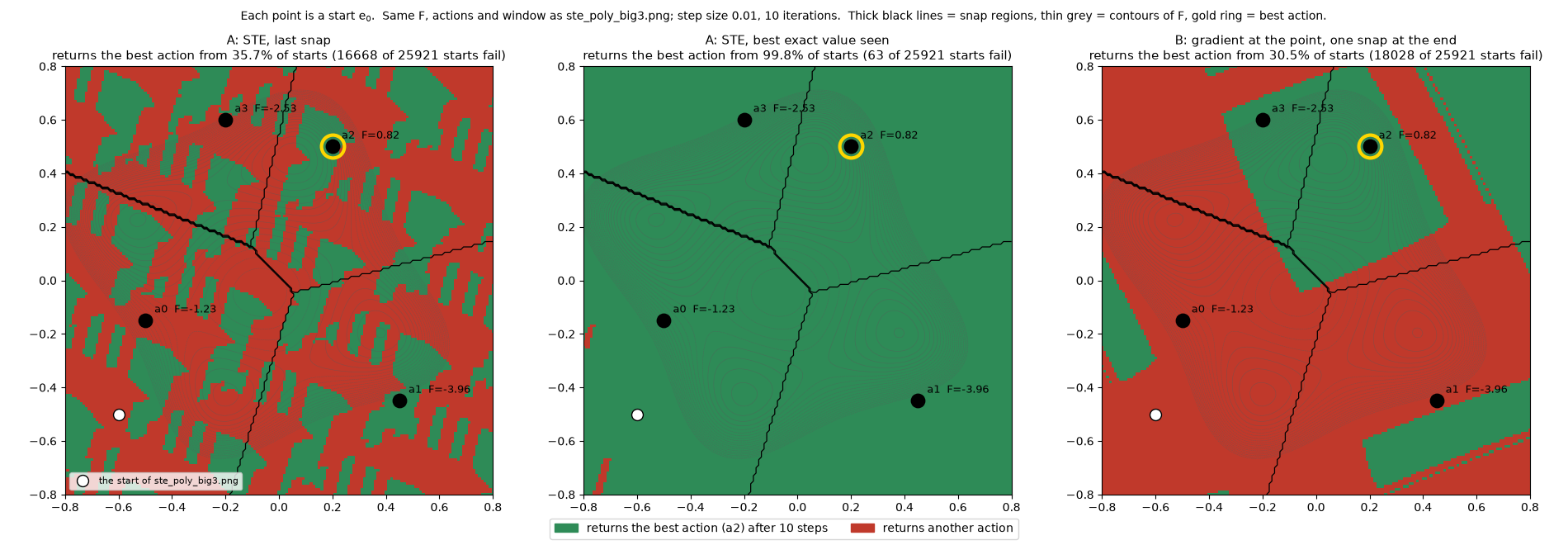}
\caption{Success maps on the four-maximum quartic of \cref{fig:poly_field} across a $161\times 161$ grid of starts ($\eta = 0.01$, $10$ steps; green = best action $a_2$ returned, red = another action; white dot = start used in \cref{fig:poly_traj}). \emph{Left:} STE returning last snap ($35.7\%$ succeed). \emph{Middle:} STE returning the best exact $R$ seen along the trajectory ($99.8\%$ succeed, driven by exact evaluation across four actions). \emph{Right:} S\&S returning the final snap ($30.5\%$ succeed, matching the basin of $a_2$'s local peak).}
\label{fig:basin}
\end{figure}

\Cref{fig:basin} complements \cref{fig:poly_field,fig:poly_traj} of \cref{sec:vector_fields} by sweeping initial points over a $161\times 161$ grid ($25{,}921$ starts) at $\eta = 0.01$ and $10$ steps.

\subsection{Gumbel-Softmax Convex-Hull Reachability and Temperature Saturation}\label{app:gs}

\begin{figure}[tbp]
\centering
\includegraphics[width=\textwidth]{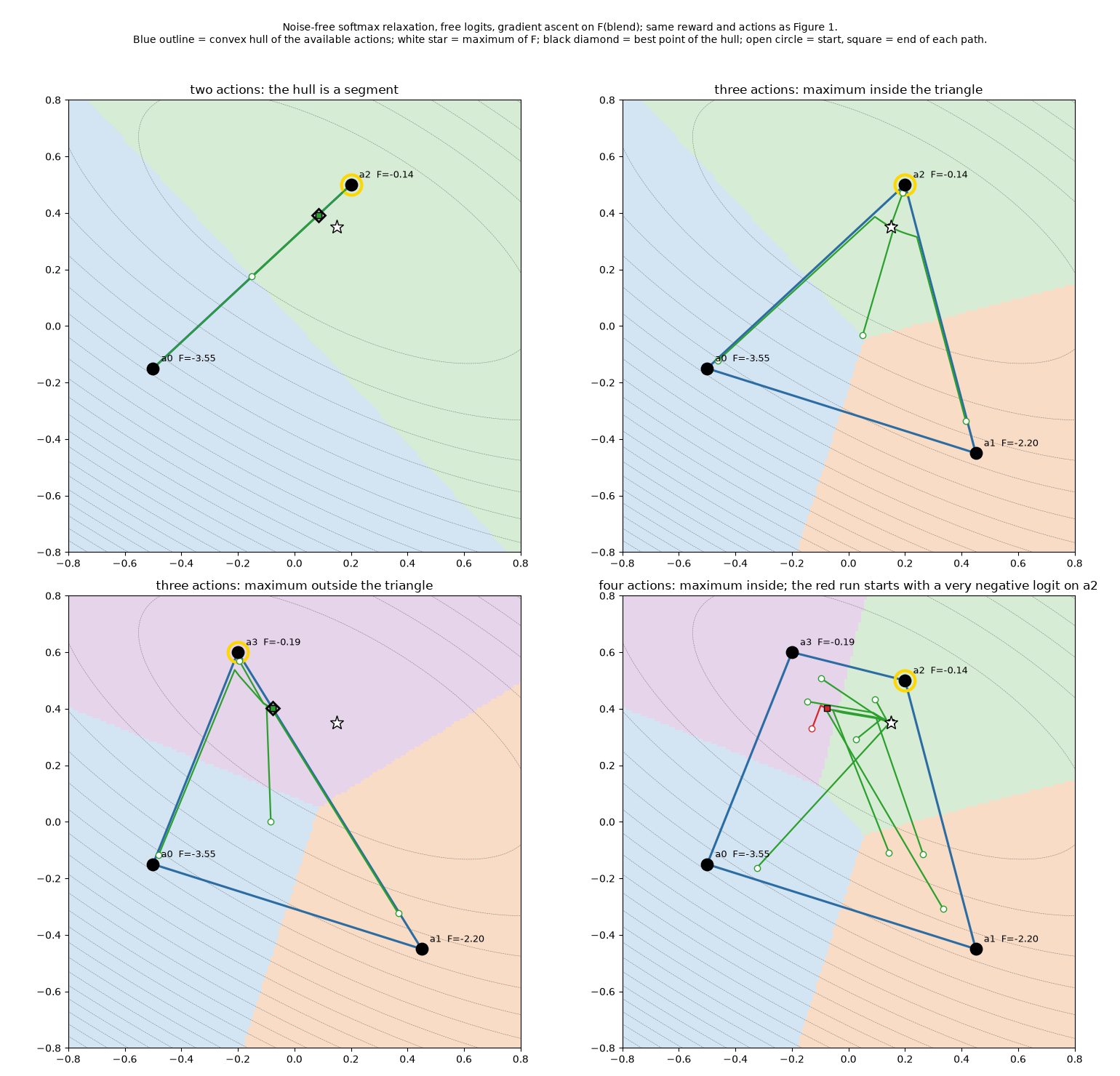}
\caption{Convex-hull reachability of the noise-free softmax relaxation on the unimodal quadratic of \cref{fig:ufield} (blue outline = hull of available actions; white star = $\zeta^*$; black diamond = hull maximizer when $\zeta^*$ lies outside). \emph{Top left:} two actions (segment). \emph{Top right:} three actions containing $\zeta^*$. \emph{Bottom left:} three actions excluding $\zeta^*$ (paths stop on edge at $(-0.077, 0.401)$). \emph{Bottom right:} all four actions; a strongly negative initial logit on $a_2$ (red path) traps the trajectory on the sub-hull of $\{a_0, a_1, a_3\}$.}
\label{fig:hull}
\end{figure}

Consider the noise-free softmax relaxation $\bar{e}(\alpha) = \sum_{a} \pi_a(\alpha) \phi(a)$ with $\pi = \operatorname{softmax}(\alpha)$ on the unimodal concave quadratic of \cref{fig:ufield}. Differentiating $F(\bar{e}(\alpha))$ with respect to $\alpha$ gives $\frac{\partial F}{\partial \alpha_a} = \pi_a (\phi(a)-\bar{e})^\top \nabla F(\bar{e})$, so one small gradient step $\Delta \alpha = \eta \nabla_\alpha F$ moves the blended embedding by
\[
    \Delta \bar{e} = \eta\, C\,\nabla F(\bar{e}) + O(\eta^2),
    \qquad
    C = \sum_{a=1}^{V} \pi_a^2 \bigl(\phi(a)-\bar{e}\bigr)\bigl(\phi(a)-\bar{e}\bigr)^\top \succeq 0.
\]
\Cref{fig:hull} illustrates what the relaxation can reach across subsets of the four actions: whenever $\zeta^*$ lies outside the convex hull (bottom left), gradient ascent terminates at the best point on the hull boundary $(-0.077, 0.401)$; whenever an action starts with a strongly negative logit (bottom right, red path), its vanishing weight $\pi_a \approx 0$ zeroes out its gradient and traps the iterate inside the sub-hull of the remaining actions. In a $200$-start experiment with $\alpha_0 \sim \mathcal{N}(0, 2^2 I_4)$, $8$ of $200$ runs still had not reached $\zeta^*$ after $20{,}000$ steps and $2$ remained trapped on sub-hull boundaries even after $200{,}000$ steps.

When logits are tied to a continuous point $\zeta$ via squared distances $\alpha_b = -\|\zeta - \phi(b)\|^2 / \tau$, the noise-free soft-snap map $s_\tau(\zeta) = \sum_b \operatorname{softmax}_b(-\|\zeta-\phi(\cdot)\|^2/\tau)\phi(b)$ induces a vector field $\nabla_\zeta F(s_\tau(\zeta))$ whose alignment with $\nabla F(\zeta)$ and saturation across an $81\times 81$ grid depend sharply on $\tau$ (\cref{tab:gs_tau}).

\begin{table}[tbp]
\centering\small
\begin{tabular}{@{}lcccc@{}}
\toprule
Temperature $\tau$ & $1.0$ & $0.1$ & $0.03$ & $0.01$ \\
\midrule
Median cosine with $\nabla F(\zeta)$ & $0.97$ & $0.73$ & $0.35$ & $0.20$ \\
Share of grid with negligible field ($<10^{-3}\max$) & $0\%$ & $21\%$ & $71\%$ & $89\%$ \\
\bottomrule
\end{tabular}
\caption{Noise-free distance-tied Gumbel-Softmax soft-snap field $\nabla_\zeta F(s_\tau(\zeta))$ on the unimodal quadratic ($81\times 81$ grid). High $\tau$ aligns with $\nabla F$ by blurring $\bar{e}$ toward the centroid; low $\tau$ approaches hard snapping at the cost of vanishing gradients over most of the space.}
\label{tab:gs_tau}
\end{table}

\section{Additional 2D Quadratic Illustrations, Value-Only Baselines, and Closed-Form Quadratic PR Control}\label{app:pr_baselines}

This appendix collects low-dimensional 2D quadratic illustrations and value-only baseline plots complementing the non-quadratic sweeps in \cref{sec:h1h2_toys}, together with the analytic closed-form quadratic policy-relaxation control.

\subsection{Worked Quadratic Examples and 2D Snap Geometry}

\begin{figure}[tbp]
\centering
\includegraphics[width=\linewidth]{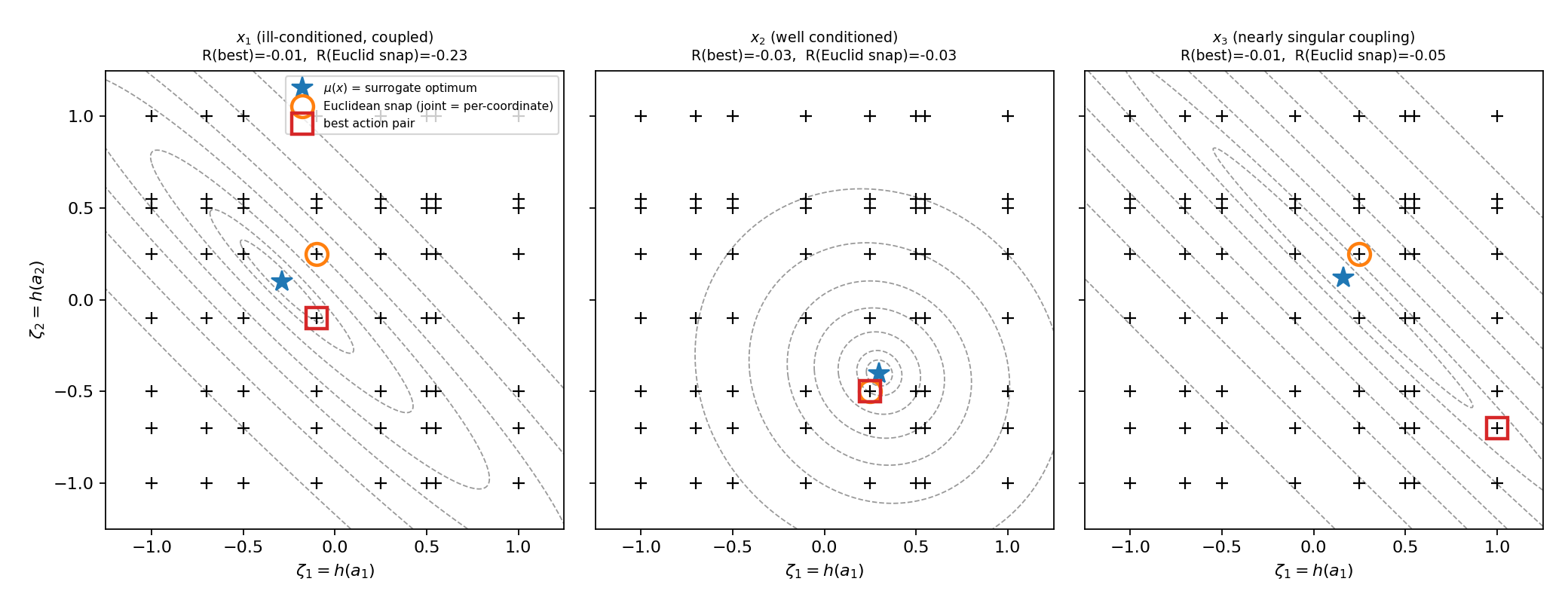}
\caption{Quadratic toy in $d=1, l=2, V=8$ ($64$ snappable pairs as crosses, level sets of $\tilde{R}$ in grey, $\mu(x)$ as star, Euclidean snap as circle, true discrete optimum as square). Context $x_2$ succeeds; $x_1$ and $x_3$ illustrate coupled anisotropic snap loss where Euclidean distance disagrees with the $M(x)$-metric.}
\label{fig:d1}
\end{figure}

\begin{itemize}
    \item \textbf{Worked $V=4, d=2, l=2$ example.} With embeddings $q_1=(1,0)$, $q_2=(0,1)$, $q_3=(-1,0)$, $q_4=(0.5,-1)$ and two coupled contexts $x_1, x_2$ (eigenvalue spans $0.14$--$4.36$ and $0.25$--$3.93$), the oracle ceiling is $V(g^\star) = -0.57$. Euclidean snapping of $\mu(x)$ yields $V = -1.49$ (the third-best pair in each context), whereas one pass of coordinate ascent on $R$ started from the Euclidean snap reaches the exact discrete optimum in both contexts.
    \item \textbf{2D visualization ($d=1, l=2, V=8$).} \Cref{fig:d1} draws all $64$ snappable action pairs in the plane for three contexts: well-conditioned $x_2$ (class~(a), snap hits the exact optimum), coupled ill-conditioned $x_1$ ($M=\bigl(\begin{smallmatrix}2&1.9\\1.9&2\end{smallmatrix}\bigr)$, class~(c), snap is $16$th best, Hamming distance $1$, normalized regret $\rho = 12.4\%$, one search step reaches the optimum), and extreme ridge $x_3$ ($M=\bigl(\begin{smallmatrix}1&0.99\\0.99&1\end{smallmatrix}\bigr)$, $\kappa=199$, class~(b), best pair is $50$th nearest in Euclidean distance so no small Euclidean shortlist contains it, yet snap regret is only $\rho = 3.8\%$ and search improves it to $\rho = 0.2\%$).
\end{itemize}

\subsection{Factorized REINFORCE and Exact Coordinate Descent on the 2D Quadratic Toy}

\begin{figure}[tbp]
\centering
\includegraphics[width=0.90\linewidth]{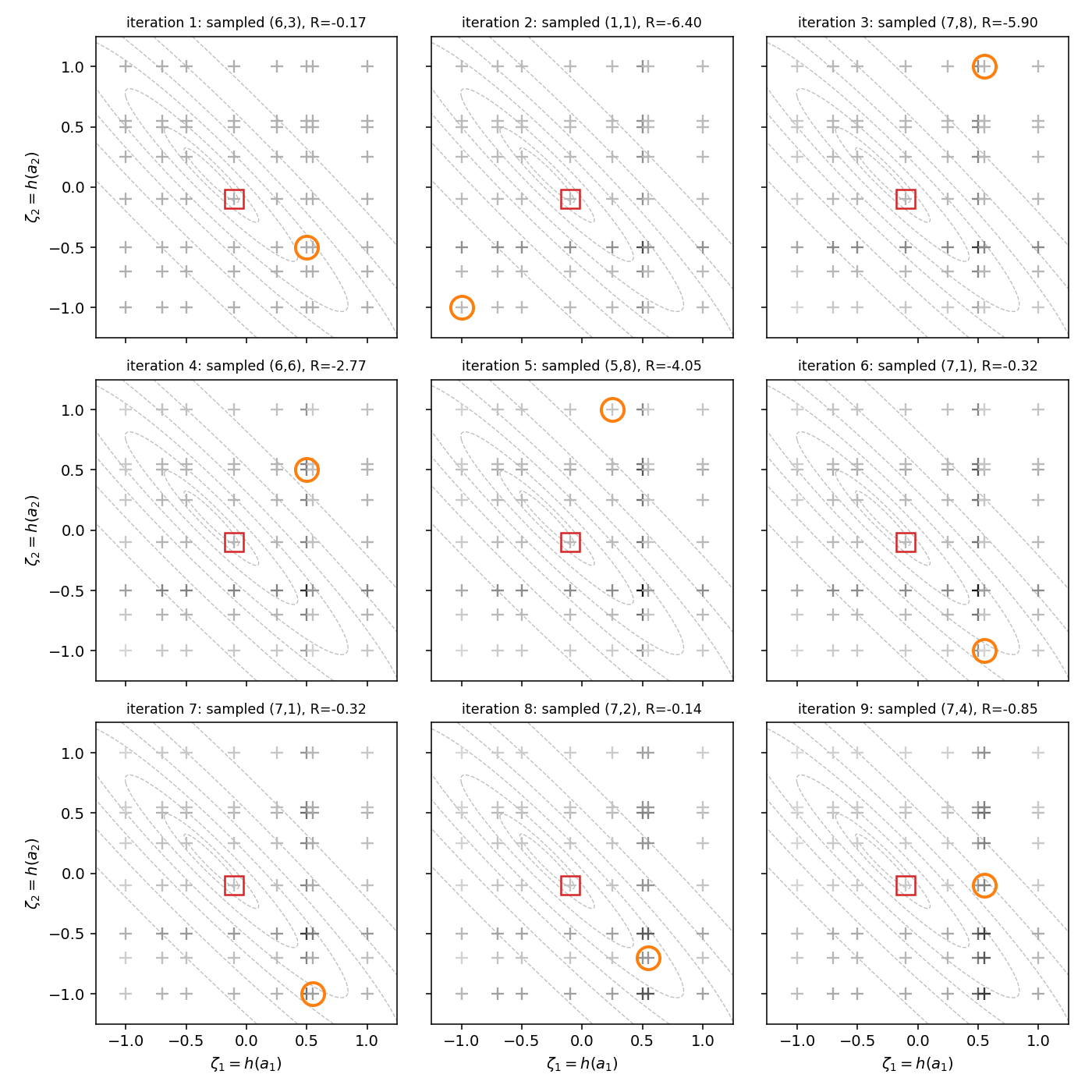}
\caption{Factorized REINFORCE ($\pi = \pi_1 \pi_2$, moving-average baseline, step size $1$, $R$ rescaled to $[0,1]$) on context $x_1$, iterations $1$--$9$ (seed $0$). Intensity indicates pair probability, circle = sampled pair, square = best pair. Over $200$ seeds, $1{,}000$ samples ($16\times$ full table enumeration) are required to reach $2.3\%$ mean regret ($50\%$ exact optimum on $x_1$; $0\%$ on $x_3$).}
\label{fig:reinforce}
\end{figure}

\begin{figure}[tbp]
\centering
\includegraphics[width=\linewidth]{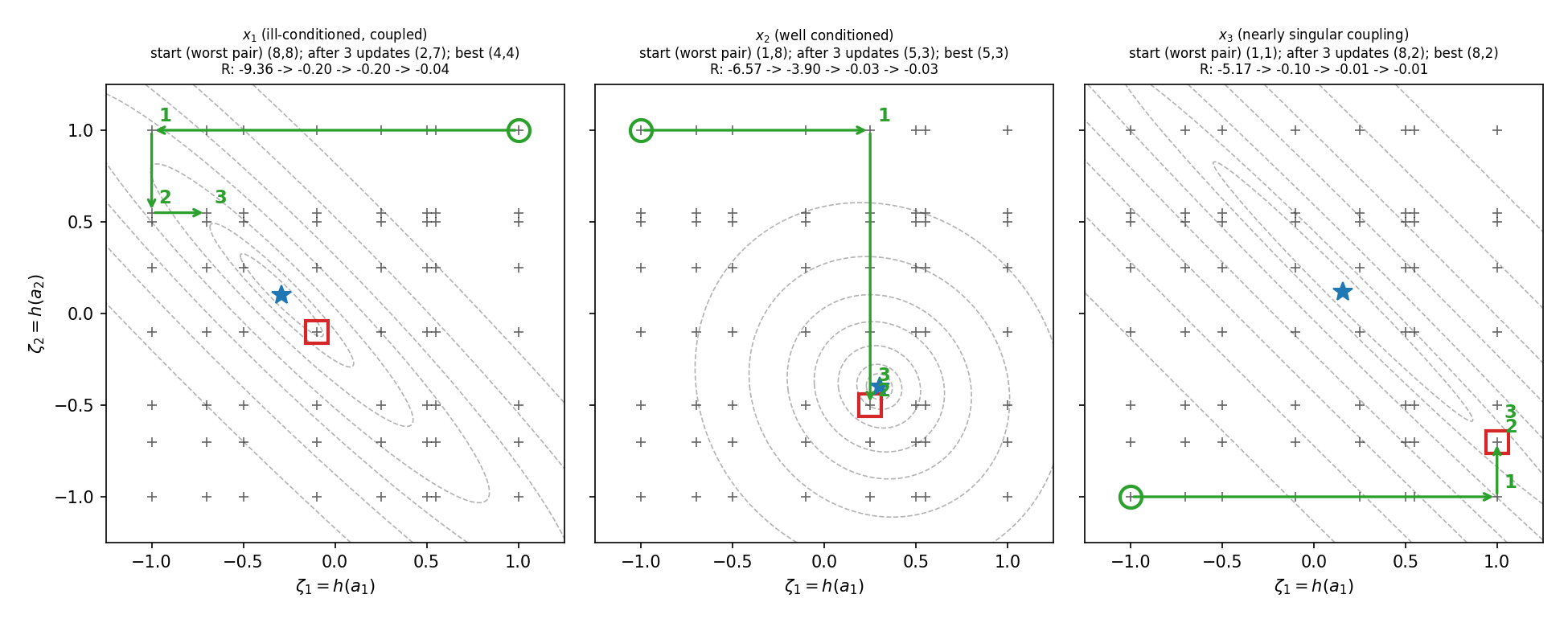}
\caption{Three exact coordinate-descent updates ($a_1 \to a_2 \to a_1$) from the worst pair of each context in \cref{fig:d1} (open circle = start, square = best pair, star = $\mu(x)$). Over $500$ random starts, exact coordinate descent achieves $2.5\%$, $0\%$, and $0.17\%$ mean regret in $\sim 20$ distinct calls, stopping at coordinate-wise optima under strong coupling ($x_1, x_3$).}
\label{fig:cd}
\end{figure}

\Cref{fig:reinforce,fig:cd} illustrate two value-only baselines on the $d=1, V=8$ quadratic contexts of \cref{fig:d1} ($64$ action pairs). Neither method observes the contours of $\tilde{R}$; both interact with $R$ solely through scalar evaluations at discrete action pairs. Factorized REINFORCE requires roughly $1{,}000$ sampled reward evaluations ($16\times$ exhaustive enumeration of all $64$ pairs) to bring normalized regret down to $2.3\%$ on $x_1$ and $1.7\%$ on $x_3$ ($0\%$ exact-optimum rate on $x_3$), whereas exact coordinate descent from random starts reaches $2.5\%$ and $0.17\%$ regret in $\sim 20$ distinct evaluations, stopping at coordinate-wise local optima under strong coupling.

\subsection{Closed-Form Quadratic Policy-Relaxation Control}\label{app:whitebox}

For a factorized product policy $\pi(a_1, a_2) = \pi_1(a_1)\pi_2(a_2)$ on the quadratic reward $R(a_1, a_2, x) = -(\zeta(a) - \mu(x))^\top M(x)(\zeta(a) - \mu(x))$, the exact expected reward decomposes into the surrogate evaluated at the mean embeddings $m_i = \sum_t \pi_i(t)\phi(t)$ minus a Jensen covariance penalty:
\begin{equation}\label{eq:whitebox_pr}
    \E_{(a_1,a_2)\sim \pi_1\pi_2}\bigl[R(a_1, a_2, x)\bigr]
    = \tilde{R}_{\mathrm{quad}}(x, [m_1; m_2]) - \operatorname{tr}\!\bigl(M_{11} C_1\bigr) - \operatorname{tr}\!\bigl(M_{22} C_2\bigr),
\end{equation}
where $C_i = \operatorname{Cov}_{\pi_i}(\phi)$ is the $d\times d$ embedding covariance of slot $i$. Equation~\eqref{eq:whitebox_pr} allows exact, zero-variance policy-gradient evaluation in $O(Vd)$ operations per slot without enumerating $V^l$ actions, isolating the structural limitations of policy relaxation from Monte Carlo sampling noise: even with zero noise, the optimizer still searches over $l(V-1)$ policy logits (or $V^l - 1$ for a joint policy) rather than $\zeta \in \R^{ld}$, requires explicit access to the quadratic Hessian blocks $M_{ii}$, and as a product distribution still stalls at coordinate-wise local optima on strongly coupled contexts such as $x_3$.

\end{document}